\documentclass[]{fairmeta}
\usepackage{amsmath,amssymb}
\usepackage{adjustbox}
\usepackage{wrapfig}
\setcitestyle{numbers,square,sort&compress}

\newcommand{\legendrowcolor}[1]{\noalign{\begingroup
  \color[HTML]{#1}\hrule height 10.1pt\kern-10.1pt\endgroup}}

\title{LeGend: Towards 3D Lesion Grounding in Multimodal Large Language Models}
\author[* 1, 2]{Wenzhuo Xu}
\author[* 1, 2]{Yan-Jie Zhou}
\author[1, 2]{Tianyi Liu}
\author[1, 2]{Jing Xu}
\author[1, 2]{Heng Guo}
\author[3, 4]{Yujian Hu}
\author[1, 2]{Jianfeng Zhang}
\author[4]{Hongkun Zhang}
\author[\dagger 1, 2]{Minfeng Xu}
\affiliation[1]{DAMO Academy, Alibaba Group, Hangzhou, China}
\affiliation[2]{Hupan Laboratory, Hangzhou, China\\}
\affiliation[3]{School of Medicine, Zhejiang University, Hangzhou, China\\}
\affiliation[4]{Department of Vascular Surgery, The First Affiliated Hospital of Zhejiang University School of Medicine, Hangzhou, China}
\contribution[*]{Equal contribution}
\contribution[\dagger]{Corresponding author}

\metadata[Model]{\url{https://huggingface.co/Alibaba-DAMO-Academy/LesionGround-8B}}
\metadata[Email]{\textcolor{metabg}{\texttt{\{\href{mailto:wenzhuo.xwz@alibaba-inc.com}{wenzhuo.xwz}, \href{mailto:zhouyanjie.zyj@alibaba-inc.com}{zhouyanjie.zyj}, \href{mailto:eric.xmf@alibaba-inc.com}{eric.xmf}\}@alibaba-inc.com}}}

\abstract{
Answer correctness and description-driven localization do not establish whether medical multimodal large language models (MLLMs) can discover all required lesions and support their judgments with complete 3D evidence. We introduce LeGend-Bench to close this evaluation gap through complete organ-scoped lesion discovery and joint assessment of judgments and their spatial evidence. Shared lesion-instance annotations connect discovery, referring localization, report linking, and verification across 13,643 organ-scoped CT records and 38,047 question--answer pairs spanning nine anatomical categories. We develop LeGend-3D for direct, query-conditioned prediction of 3D lesion sets through supervised fine-tuning (SFT), and introduce Set-GRPO, a GRPO-based method that optimizes localization and target coverage using one-to-one 3D matching and set-size-normalized overlap rewards. SFT raises overall target mIoU across the three localization tasks from 0.41\% to 33.83\%. LeGend-3D substantially outperforms the evaluated generalist and medical MLLMs and surpasses the fully supervised nnDetection baseline in overall localization and complete-set recovery on the shared discovery cohort. Set-GRPO further outperforms the compared post-training strategies in small-target recall and multi-target recovery on the evaluated discovery subset. LeGend-Bench reveals a pronounced judgment--evidence gap: despite 98.19\% verdict accuracy on Supported verification queries, LeGend-3D achieves only 43.26\% joint verdict--grounding success. Cross-query analysis additionally exposes predictions that localize real but unrequested lesions, demonstrating the importance of evaluating query-specific target selection alongside localization accuracy.
}

\begin{document}
\thispagestyle{firstheader}
\maketitle
\pagestyle{empty}

\section{Introduction}
\label{sec:introduction}

\begin{figure}[htbp]
\centering
\includegraphics[width=\textwidth]{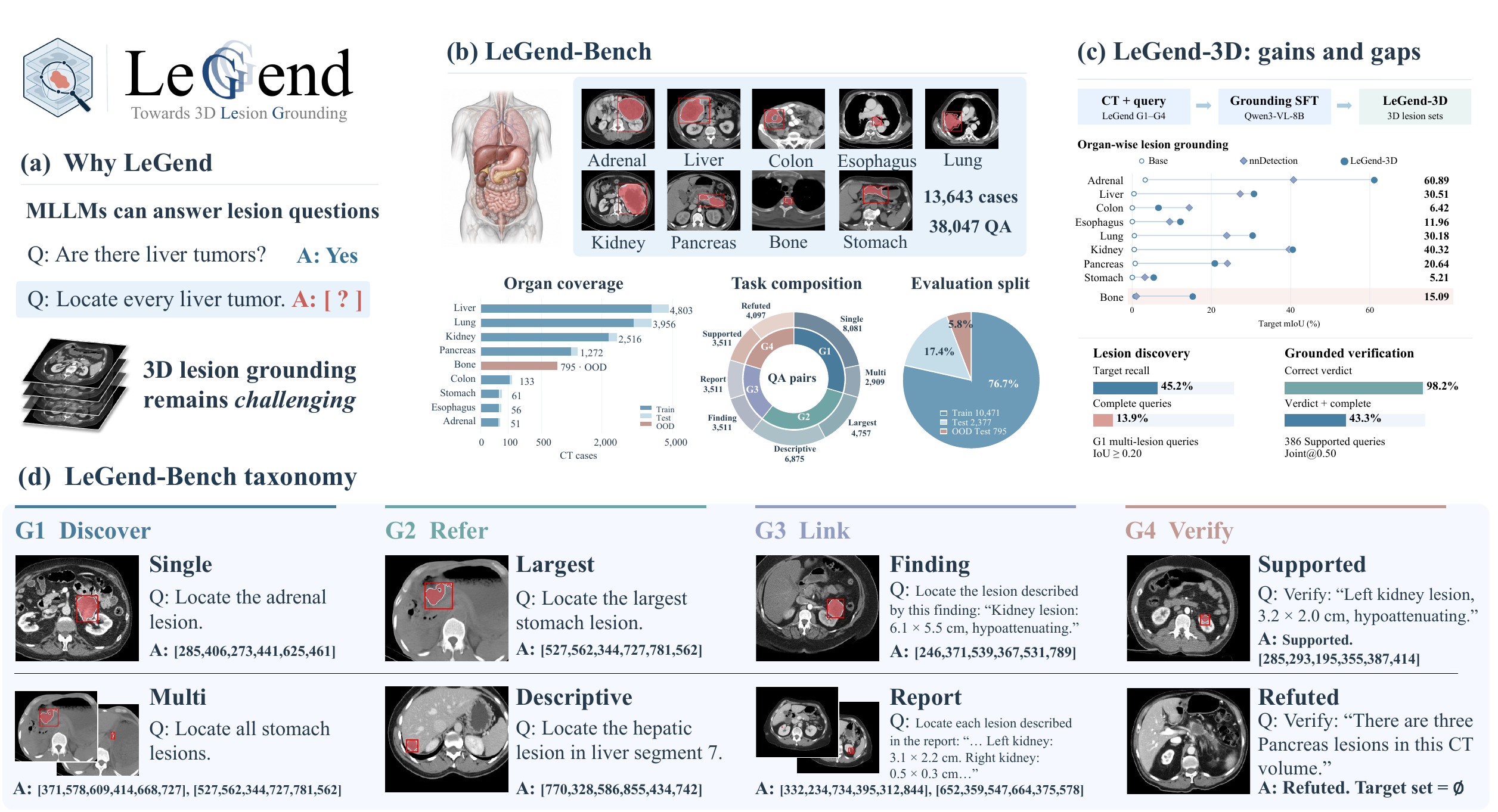}
\caption{\textbf{Overview of LeGend.} \textbf{(a)} Correct answers need not imply complete spatial grounding. \textbf{(b)} Dataset coverage and composition (eight-organ core). \textbf{(c)} LeGend-3D training and matched G1 comparisons; Bone uses separate designated-target evaluation. Bars contrast target recall with complete discovery, and verdict accuracy with joint grounding on Supported queries. Complete recovery requires all eligible targets and no extra predictions. \textbf{(d)} Discovery, referring localization, report linking, and verification share lesion-instance annotations.}
\label{fig:overview}
\vspace{1pt}
\end{figure}

Medical multimodal large language models (MLLMs) support visual question answering and radiological description~\citep{moor2023medflamingo,li2023llavamed,wu2023radfm}. Lesion-related questions also require spatial evidence: answering \emph{Are there liver tumors?} should identify the supporting lesions, while \emph{Locate every liver tumor} requires recovering the full set of relevant instances. These requirements connect answer correctness to accurate, complete, and query-specific localization. We study language-conditioned 3D lesion grounding in computed tomography (CT), where a query specifies the lesion set to be recovered (Figure~\ref{fig:overview}).

Existing resources provide substantial spatial supervision. DeepLesion and ULS23 support lesion detection and segmentation~\citep{yan2018deeplesion,degrauw2024uls23}; AbdomenAtlas 3.0 combines CT, tumor masks, and detailed reports~\citep{bassi2025radgpt}; and ReXGroundingCT associates free-text findings with spatial targets in chest CT~\citep{baharoon2025rexgroundingct}. Beyond locating lesions supplied through individual descriptions~\citep{jiang2026gleve}, organ-scoped discovery requires identifying all eligible targets without these instance-specific cues. Claim verification further requires evaluating whether a correct judgment is accompanied by the required spatial evidence. Aggregate overlap and verdict accuracy alone do not capture these capabilities: accurate boxes can coexist with omissions, and a correct answer can accompany incomplete localization.

We introduce \textbf{LeGend-Bench} to evaluate complete organ-scoped lesion discovery and the spatial evidence accompanying model judgments. We harmonize public annotations and automatically annotated, human-reviewed private data into shared lesion-instance inventories linking CT, masks, and report findings (Figure~\ref{fig:pipeline-method}). Each query specifies an organ covered by the source annotations. These inventories connect discovery (G1), referring localization (G2), report linking (G3), and verification (G4) across \textbf{13,643 organ-scoped CT records} and \textbf{38,047 QA pairs} spanning nine anatomical categories. Shared identities enable joint assessment of query-specific selection, missed and extra predictions, complete-set recovery, and verdict--grounding consistency.

Using this supervision, we develop \textbf{LeGend-3D}, adapting Qwen3-VL-8B to predict query-conditioned 3D lesion sets. SFT establishes coordinate prediction, while \textbf{Set-GRPO} adds direct spatial feedback through one-to-one 3D overlap and set-size normalization. This connects supervised grounding with optimization of the resulting lesion sets.

Evaluation reveals both grounding gains and residual capability gaps. SFT increases G1--G3 target mIoU from 0.41\% to 33.83\%, outperforming the evaluated MLLMs; LeGend-3D also surpasses nnDetection in overall localization and complete-set recovery on the shared discovery cohort. Existing organ-grounding or lesion-QA capabilities do not ensure fine-grained lesion localization. Joint evaluation exposes incomplete discovery, correct verdicts with incomplete spatial evidence, and selection of real but unrequested lesions. Small- and multi-target deficits persist after composition adjustment. Set-GRPO improves targeted recovery, with examples of refined localization and recovered lesions. Together, these results connect capability assessment to model improvement.

Our contributions are threefold:
\begin{enumerate}
\item \textbf{A benchmark for complete lesion discovery and evidence-grounded verification.} Beyond description-driven localization, LeGend-Bench evaluates whether medical MLLMs can discover all eligible lesions in a queried organ and whether correct judgments are accompanied by accurate and complete 3D localization. Shared instance identities link discovery, referring, report linking, and verification, enabling cross-query analysis of omitted or unrequested lesions and the spatial evidence accompanying correct judgments.
\item \textbf{Query-conditioned 3D lesion grounding with set-level refinement.} We develop LeGend-3D, which directly predicts sets of 3D lesion boxes from CT volumes and natural-language queries through supervised fine-tuning. We further introduce Set-GRPO, adapting GRPO with set-level spatial rewards to refine localization and target coverage, improving small-lesion and multi-lesion recovery.
\item \textbf{Strong grounding performance and capability gaps revealed by joint evaluation.} LeGend-3D substantially outperforms the evaluated generalist and medical MLLMs in 3D lesion grounding and surpasses nnDetection in overall localization and complete-set recovery on the shared lesion-discovery cohort. Joint evaluation distinguishes models with comparable judgment accuracy but markedly different spatial evidence quality. Further analyses reveal query-selection errors and persistent small- and multi-target difficulties after adjustment for measured data composition.
\end{enumerate}

\section{Related Work}
\label{sec:related-work}

\paragraph{Medical Multimodal Large Language Models.}
Biomedical instruction tuning and radiology-oriented pretraining have enabled medical visual question answering and report generation, as illustrated by LLaVA-Med and RadFM~\citep{li2023llavamed,wu2023radfm}. Subsequent generalist models broaden medical image understanding and multimodal reasoning, including Lingshu, Hulu-Med, and Fleming-VL~\citep{xu2025lingshu,jiang2025hulumed,shu2025flemingvl}. Spatial capabilities are also emerging: M3D supports 3D grounding and segmentation, while MedGemma 1.5 includes volumetric interpretation and chest-radiograph localization~\citep{bai2024m3d,sellergren2026medgemma15}. These advances motivate examining performance at the level of query-selected lesion instances. LeGend evaluates accurate and complete 3D lesion-set recovery and whether correct judgments are accompanied by the required spatial evidence.

\paragraph{Medical Visual Grounding.}
MS-CXR and MedGround associate text with spatial regions in 2D medical images~\citep{boecking2024mscxr,zhang2026medground}. In volumetric imaging, M3D-RefSeg provides referring descriptions and segmentation masks, and RadGenome-Chest CT links report sentences and question--answer pairs to anatomical regions~\citep{bai2024m3d,zhang2024radgenome}. More directly related to lesion grounding, AbdomenAtlas 3.0 connects CT and tumor masks with detailed reports~\citep{bassi2025radgpt}, while ReXGroundingCT associates free-text findings with 3D segmentations of lung and pleural abnormalities, including focal and non-focal findings~\citep{baharoon2025rexgroundingct}. These resources already provide substantial language-linked spatial supervision. LeGend builds on this foundation with an evaluation protocol connecting description-driven localization to complete discovery of eligible lesions in a queried organ and joint verdict--grounding correctness. Shared lesion-instance annotations support assessment of query-specific selection, missed and extra predictions, and complete-set recovery within the retained annotation scope (Table~\ref{tab:dataset-comparison}).

\paragraph{Reinforcement Learning for Visual Grounding.}
Coordinate-token SFT supervises output sequences, whereas reinforcement learning can provide feedback based on spatial overlap. Visual-RFT uses detection IoU rewards, and GRPO supports policy updates based on relative rewards among sampled responses~\citep{liu2025visualrft,shao2024deepseekmath}. MedLoc-R1 addresses sparse rewards in medical grounding through performance-aware scheduling of localization reward criteria~\citep{yang2026medlocr1}. UniVG-R1 combines supervised reasoning initialization with rule-based RL and difficulty-aware weighting~\citep{bai2025univgr1}. Set-GRPO applies one-to-one 3D matching and set-size-normalized overlap feedback to lesion-set prediction within standard GRPO (Sec.~\ref{sec:targeted-rl}). The supplement documents the adapted comparison strategies and additional supervision variants.

\section{LeGend-Bench}
\label{sec:benchmark}
\begin{table}[!t]
\caption{Selected medical language--spatial datasets. $\checkmark$ denotes an explicit task or evaluation protocol, not potential uses of the annotations; -- denotes unestablished support or an unreported count. Joint verification evaluates verdicts with spatial evidence. Counts use source-specific units; definitions appear in the supplement.}
\label{tab:dataset-comparison}
\centering
\begingroup
\small
\setlength{\tabcolsep}{2.5pt}
\renewcommand{\arraystretch}{1.16}
\begin{adjustbox}{max width=\textwidth}
\begin{tabular}{@{}lllllcccc@{}}
\toprule
\textbf{Dataset} & \textbf{Images/CTs} & \textbf{Text supervision} & \textbf{Target} & \textbf{Spatial format} & \textbf{Report-linked} & \textbf{Multi-target queries} & \textbf{Complete discovery} & \textbf{Joint verification} \\
\midrule
MedGround~\citep{zhang2026medground}
& 35.5K images & 35.5K triplets & Lesion / structure & 2D boxes & -- & $\checkmark$ & -- & -- \\
\addlinespace[3pt]
M3D-RefSeg~\citep{bai2024m3d}
& 210 CTs & -- & Anatomy & 3D masks/boxes & -- & -- & -- & -- \\
\addlinespace[3pt]
RadGenome-Chest CT~\citep{zhang2024radgenome}
& 25.7K CTs & 1.3M QA & Anatomy & 3D masks & $\checkmark$ & -- & -- & -- \\
\addlinespace[3pt]
ReXGroundingCT~\citep{baharoon2025rexgroundingct,rexgroundingct2026leaderboard}
& 3.1K CTs & 8.0K pairs & Finding & 3D masks & $\checkmark$ & $\checkmark$ & -- & -- \\
\addlinespace[3pt]
AbdomenAtlas 3.0~\citep{bassi2025radgpt}
& 9.3K CTs & 9.3K report sets & Tumor & 3D masks & $\checkmark$ & -- & -- & -- \\
\midrule
\legendrowcolor{E8F2FF}
\textbf{LeGend-Bench}
& 13.6K records & 38.0K QA & Lesion & 3D boxes & $\checkmark$ & $\checkmark$ & $\checkmark$ & $\checkmark$ \\
\bottomrule
\end{tabular}%
\end{adjustbox}\par
\endgroup

\par\medskip
\begin{minipage}{\linewidth}
\centering
\includegraphics[width=\linewidth]{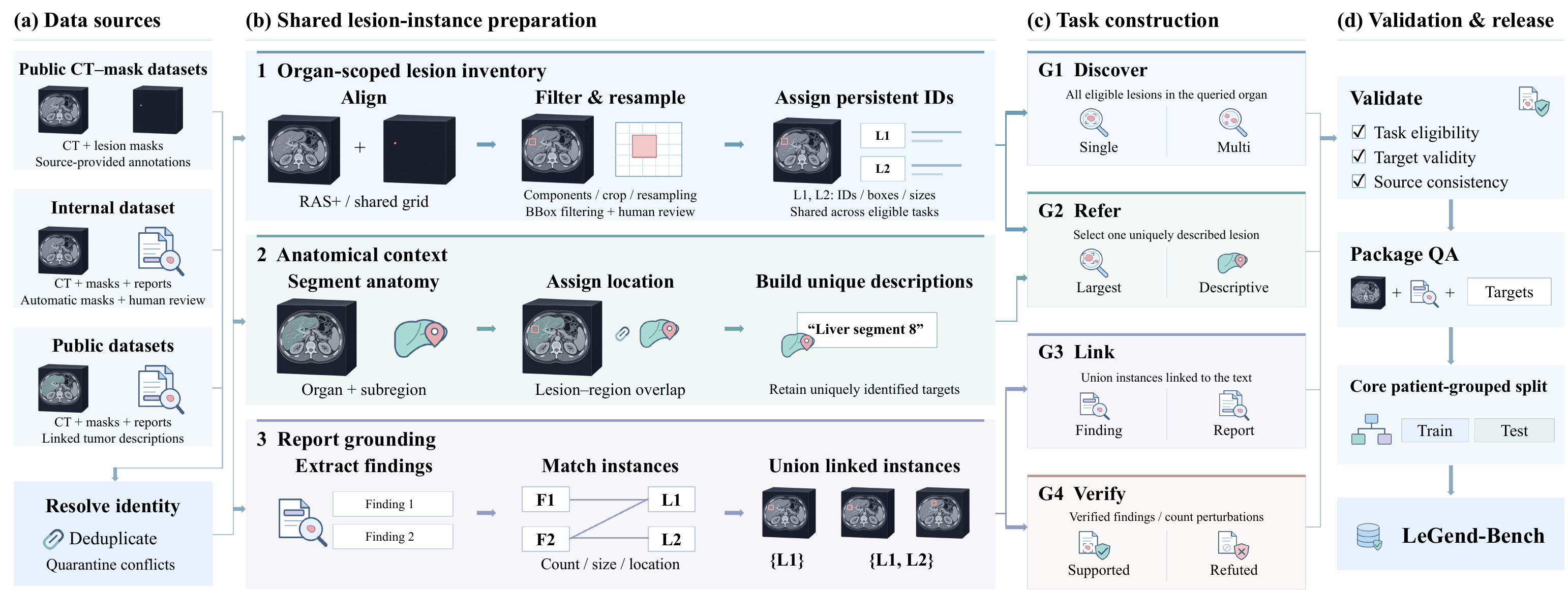}
\captionof{figure}{\textbf{LeGend-Bench construction pipeline.} \textbf{(a)} Source harmonization and deduplication. \textbf{(b)} Lesion indexing, anatomical assignment, and finding--instance association. \textbf{(c)} Four task groups with two subtypes each. \textbf{(d)} Validation, QA packaging, and patient-grouped splits. CT illustrations are synthetic.}
\label{fig:pipeline-method}
\end{minipage}

\end{table}

\subsection{Data Sources and Construction}
LeGend-Bench extends description-driven localization to complete lesion discovery within a queried organ and verification grounded in accurate, complete 3D localization (Table~\ref{tab:dataset-comparison}). It comprises 13,643 CT records and 38,047 QA pairs across nine anatomical categories, combining public CT--mask resources, internal CT--mask--report records, and AbdomenAtlas3.0Mini~\citep{bassi2025radgpt} (Figure~\ref{fig:overview}(b)). Each record pairs a CT input with an anatomical scope and may support multiple queries. The eight-organ core is complemented by a separately evaluated designated-target Bone localization setting. We broadly consolidate public CT lesion-segmentation resources, retaining their lesion annotations (the supplementary source inventory). Private-source masks are automatically annotated and manually reviewed; lesion bounding-box filtering also includes human review.

We harmonize these resources into shared lesion-instance annotations for all four tasks (Figure~\ref{fig:pipeline-method}(a,b)). After deduplication checks and CT--mask alignment, retained instances receive persistent IDs, 3D boxes, and mask-derived attributes. Rule-based and Qwen-assisted processing links report findings to instances; consistency checks reject conflicting or unresolved associations from the affected tasks. Each query specifies an organ and selects its targets from this common inventory. Source contributions, preprocessing, and eligibility checks are detailed in the supplementary construction details. We will publicly release the complete LeGend-Bench dataset, annotations, and data processing pipeline upon acceptance.

\subsection{Task Formulation}
Given CT $V$ and query $q$, the target is an unordered set $G(q)=\{g_j\}_{j=1}^{m}$, where $g_j=[x_1,y_1,z_1,x_2,y_2,z_2]\in[0,1000]^6$ denotes box corners in normalized input coordinates. The tasks separate exhaustive discovery (G1), query-specific selection (G2/G3), and verdict--evidence consistency (G4) using shared instances (Figures~\ref{fig:overview}(d) and~\ref{fig:pipeline-method}(c)). Completeness refers to the eligible instances requested.

\textbf{G1: Discover.} Recover all eligible lesions in the queried organ without individual lesion descriptions; queries include one to four retained lesions. \textbf{G2: Refer.} Select the unique largest lesion by mask volume (\emph{Largest}) or the unique lesion matching an anatomical description (\emph{Descriptive}); fallback and tie rules are given in the supplement. \textbf{G3: Link.} Localize the lesion or group described by a finding. The report-level variant returns the union of instances linked to its grounded findings, counting each once. G3 targets only text-referenced instances, whereas G1 requests all eligible instances. \textbf{G4: Verify.} Classify a claim as Supported or Refuted, returning the associated lesion set for Supported and an empty set for Refuted. Refuted claims include perturbed lesion counts; their empty target denotes claim rejection, not lesion absence.

Shared instance identities enable comparisons across queries on the same CT. A prediction may correctly localize a real lesion yet fail a selective query because that lesion was not requested. G4 further separates correct judgments from judgments supported by complete spatial evidence.

\subsection{Splits and Evaluation}
After validation and QA packaging (Figure~\ref{fig:pipeline-method}(d)), queries from the same CT record share a partition, with available patient and cross-source identities constraining grouped splits. The eight-organ core contains 30,912 training and 6,340 test queries, with no shared recorded patient identifiers. Mapped DeepTumorVQA--AbdomenAtlas records retain official training/held-out assignments~\citep{chen2025deeptumorvqa}; records without usable assignments are excluded.

We measure spatial overlap, complete-set recovery, and verdict--grounding consistency to distinguish locating some lesions from satisfying the full query. Predictions and targets are matched one-to-one to maximize total 3D IoU. \textbf{Target mIoU} averages matched IoU over all ground-truth targets, assigning zero to unmatched targets. \textbf{Precision@$\tau$} and \textbf{Recall@$\tau$} divide the number of matched pairs with IoU $\geq\tau$ by the prediction and target counts, respectively. \textbf{Complete@$\tau$} requires valid output, every target matched at IoU $\geq\tau$, and no extra boxes. We use $\tau=0.20$ for coarse recovery and $0.50$ for stricter localization.

For G4, fixed parsing rules (detailed in the supplement) map textual verdicts to Supported or Refuted; ambiguous or unparseable verdicts count as incorrect. Verdict balanced accuracy (BA) averages class accuracies; target mIoU covers all true Supported targets regardless of the predicted verdict. Joint success requires a correct verdict and Complete@0.50 for Supported, or a correct verdict and valid empty output for Refuted. We report joint success separately by class. Empty targets receive no artificial IoU, and missing or failed predictions remain in the evaluation denominators.

\section{LeGend-3D}
\label{sec:method}
We first establish LeGend-3D through supervised lesion-set prediction, then apply Set-GRPO to refine its spatial outputs. Throughout the paper, LeGend-3D denotes the SFT model; Set-GRPO denotes its post-trained variant. Both use the same query-conditioned box-set output interface.

\subsection{Supervised Lesion-Set Prediction}
We represent CT $V$ as an ordered video of axial slices and provide it with query $q$ to Qwen3-VL-8B-Instruct~\citep{bai2025qwen3vl}. The model directly generates six-coordinate boxes in the normalized input coordinate system defined in Sec.~\ref{sec:benchmark}. G1--G3 responses contain a single box or a numbered list of boxes; G4 responses additionally state the verdict, followed by supporting boxes or an explicit empty-target statement. Boxes are serialized in the supplied annotation order, while evaluation matches predictions as an unordered set.

For a serialized target response $y$, supervised fine-tuning minimizes the autoregressive token loss,
\begin{equation}
\mathcal L_{\mathrm{SFT}}=-\mathbb E_{(V,q,y)}\sum_t\log p_\theta(y_t\mid V,q,y_{<t}),
\end{equation}
including verdict, answer-text, and coordinate tokens. We jointly train on G1--G4 with LoRA~\citep{hu2022lora} applied to the vision encoder, aligner, and language model. At inference, greedy decoding produces the response, which is parsed into a box set and, for G4, a verdict. Training and decoding settings are given in Sec.~\ref{sec:experiments}.

\begin{table}[!t]
\centering
\caption{\textbf{LeGend-Bench results} (\%, $\uparrow$). G1--G3: target mIoU and pooled recall (R); C@.50: strict set recovery on 740 G1/Multi queries. G4: tolerant verdict BA, mIoU over all true Supported queries, and Joint@.50 (correct verdict and Complete@.50 over all 386 Supported queries). Direct/Agg.: 3D prediction/slice aggregation; both Qwen3-VL-8B rows share video-based G4 results. LocateAnything uses 128-slice Supported grounding. \textemdash: unavailable/inapplicable. Confidence intervals, paired SFT differences, input adaptations, and verdict diagnostics appear in the supplement.}
\label{tab:main-results}
\begingroup
\scriptsize
\setlength{\tabcolsep}{2.5pt}
\renewcommand{\arraystretch}{1.12}
\begin{adjustbox}{max width=\textwidth}
\begin{tabular}{@{}lcccccccccccccc@{}}
\toprule
\multirow{2}{*}{\textbf{Model}} &
\multirow{2}{*}{\textbf{Grounding}} &
\multicolumn{3}{c}{\textbf{G1: Discovery}} &
\multicolumn{2}{c}{\textbf{G2: mIoU}} &
\multicolumn{2}{c}{\textbf{G3: mIoU}} &
\multicolumn{3}{c}{\textbf{G4: Verification}} &
\multicolumn{3}{c}{\textbf{G1--G3 summary}} \\
\cmidrule(lr){3-5}\cmidrule(lr){6-7}\cmidrule(lr){8-9}\cmidrule(lr){10-12}\cmidrule(lr){13-15}
& & \textbf{Single} & \textbf{Multi} & \textbf{C@.50}
& \textbf{Largest} & \textbf{Descriptive}
& \textbf{Finding} & \textbf{Report}
& \textbf{BA} & \textbf{Supp. mIoU} & \textbf{Joint@.50}
& \textbf{Target mIoU} & \textbf{R@.20} & \textbf{R@.50} \\
\midrule
\legendrowcolor{F3F8FD}
\multicolumn{15}{l}{\textit{Generalist MLLMs}} \\
Qwen3-VL-2B~\citep{bai2025qwen3vl} & Direct & 0.01 & 0.03 & 0.00 & 0.05 & 0.01 & 0.21 & 0.27 & 40.49 & 0.11 & 0.00 & 0.06 & 0.03 & 0.00 \\
Qwen3-VL-4B~\citep{bai2025qwen3vl} & Direct & 0.12 & 0.01 & 0.00 & 0.06 & 0.01 & 0.05 & 0.08 & 46.83 & 0.00 & 0.00 & 0.05 & 0.01 & 0.00 \\
Qwen3-VL-8B~\citep{bai2025qwen3vl} & Direct & 1.01 & 0.09 & 0.00 & 0.69 & 0.15 & 0.41 & 0.27 & 50.00 & 0.00 & 0.00 & 0.41 & 0.43 & 0.00 \\
Qwen3-VL-8B~\citep{bai2025qwen3vl} & Agg. & 2.30 & 0.87 & 0.00 & 1.49 & 0.24 & 0.04 & 0.01 & 50.00 & 0.00 & 0.00 & 0.97 & 0.86 & 0.00 \\
InternVL3.5-8B~\citep{wang2025internvl35} & Agg. & 7.09 & 3.99 & 0.00 & 3.30 & 3.04 & 4.32 & 2.56 & 50.00 & 0.00 & 0.00 & 4.22 & 6.77 & 0.98 \\
LocateAnything-3B~\citep{wang2026locateanything} & Agg. & 3.40 & 2.40 & 0.00 & 0.72 & 1.61 & 3.54 & 3.58 & \textemdash & 3.54 & \textemdash & 2.37 & 1.48 & 0.14 \\
\midrule
\legendrowcolor{F3F8FD}
\multicolumn{15}{l}{\textit{Medical MLLMs}} \\
M3D-Phi-4B~\citep{bai2024m3d} & Direct & 1.49 & 0.91 & 0.00 & 1.76 & 0.39 & 2.70 & 2.69 & \textemdash & 2.39 & \textemdash & 1.30 & 1.60 & 0.14 \\
M3D-LaMed-Llama-2-7B~\citep{bai2024m3d} & Direct & 0.50 & 0.38 & 0.00 & 0.57 & 0.20 & 1.28 & 1.47 & \textemdash & 0.74 & \textemdash & 0.55 & 0.55 & 0.01 \\
Lingshu-7B~\citep{xu2025lingshu} & Agg. & 2.86 & 1.52 & 0.00 & 1.41 & 1.15 & 1.37 & 1.26 & 71.12 & 0.31 & 0.00 & 1.66 & 0.53 & 0.00 \\
MedGemma-1.5-4B~\citep{sellergren2026medgemma15} & Agg. & 4.84 & 1.52 & 0.00 & 1.73 & 2.21 & 2.18 & 1.92 & 7.38 & 0.07 & 0.00 & 2.46 & 2.05 & 0.07 \\
Hulu-Med~\citep{jiang2025hulumed} & Agg. & 0.09 & 0.08 & 0.00 & 0.09 & 0.09 & 0.23 & 0.47 & 57.84 & 0.30 & 0.00 & 0.13 & 0.04 & 0.00 \\
Fleming-VL~\citep{shu2025flemingvl} & Agg. & 3.93 & 2.15 & 0.00 & 1.43 & 1.10 & 2.30 & 1.65 & 56.33 & 0.17 & 0.00 & 2.15 & 1.35 & 0.00 \\
RadSight-4B~\citep{liu2026radsight} & Direct & 0.71 & 0.22 & 0.00 & 0.69 & 0.28 & 0.30 & 0.34 & 41.95 & 0.08 & 0.00 & 0.41 & 0.46 & 0.01 \\
RadSight-8B~\citep{liu2026radsight} & Direct & 0.68 & 0.41 & 0.00 & 0.89 & 0.32 & 0.71 & 0.91 & 56.64 & 0.23 & 0.00 & 0.57 & 0.75 & 0.01 \\

\midrule
\legendrowcolor{F3F8FD}
\multicolumn{15}{l}{\textit{Supervised adaptation on LeGend}} \\
M3D-LaMed-Llama-2-7B + SFT~\citep{bai2024m3d} & Direct & 3.04 & 0.53 & 0.00 & 1.67 & 1.39 & 10.44 & 10.34 & 97.23 & 10.63 & 9.33 & 2.93 & 4.45 & 1.41 \\
\legendrowcolor{E8F2FF}
LeGend-3D-8B (SFT) (ours) & Direct & \textbf{36.82} & \textbf{25.71} & \textbf{5.81} & \textbf{37.97} & \textbf{31.89} & \textbf{43.54} & \textbf{43.16} & \textbf{97.87} & \textbf{43.22} & \textbf{43.26} & \textbf{33.83} & \textbf{58.54} & \textbf{35.54} \\
\bottomrule
\end{tabular}
\end{adjustbox}
\endgroup

\end{table}

\subsection{Set-GRPO for Lesion-Set Refinement}
\label{sec:targeted-rl}
Coordinate-token SFT supervises serialized box sequences, whereas lesion grounding is evaluated over unordered spatial sets. We introduce Set-GRPO within standard GRPO~\citep{shao2024deepseekmath} to directly reward localization overlap and target coverage, providing spatial feedback for refining inaccurate boxes and recovering missed targets. We form an RL subset of 6,737 LeGend-Bench training queries with their lesion-instance boxes; training-data details appear in the supplement. For valid predictions $B$ and nonempty targets $G$, the reward is
\begin{equation}
R_{\mathrm{set}}(B,G)=\frac{\sum_{(i,j)\in\mathcal M^*}\operatorname{IoU}_{3D}(b_i,g_j)}{\max(|B|,|G|)},
\end{equation}
where $\mathcal M^*$ maximizes summed 3D IoU under one-to-one matching. Each target earns credit at most once; unmatched targets contribute zero, and normalization by the larger set size accounts for excess predictions. Invalid outputs receive zero reward. This order-invariant reward combines overlap and coverage. GRPO updates the policy using relative rewards among responses to the same query; inference remains direct box-set generation.

\section{Experiments}
\label{sec:experiments}
We evaluate lesion grounding, complete discovery, and verdict--grounding consistency, then analyze residual errors, Set-GRPO refinement, and additional adaptation settings.

\subsection{Experimental Setup}
We compare generalist and medical MLLMs, supervised grounding models, and nnDetection using the protocol in Sec.~\ref{sec:benchmark}. The core test set contains 2,152 G1, 2,541 G2, 772 G3, and 875 G4 queries; G1--G3 pool 6,939 target occurrences. Table~\ref{tab:main-results} distinguishes models evaluated without LeGend training from supervised adaptations. Each baseline is adapted according to the input protocol described in its original work, retaining model-specific volumetric, video, or slice-based processing. Output conversion maps predictions to the common 3D evaluation space; input routes and parsing rules are documented in the supplement.

Unless explicitly labeled as Set-GRPO or an additional adaptation, LeGend-3D results use the SFT checkpoint. LeGend-3D uses vision, aligner, and language-model LoRA and trains for 4,800 updates with effective batch size 32, reporting the planned final checkpoint. Inference uses up to 128 axial frames and greedy generation capped at 256 tokens. We also fine-tune M3D-LaMed-Llama-2-7B for 4,800 updates on G1--G4; it consumes a native $32\times256\times256$ volume. Full optimization and decoding settings appear in the supplement.

\begin{figure}[!t]
\centering
\includegraphics[width=\linewidth]{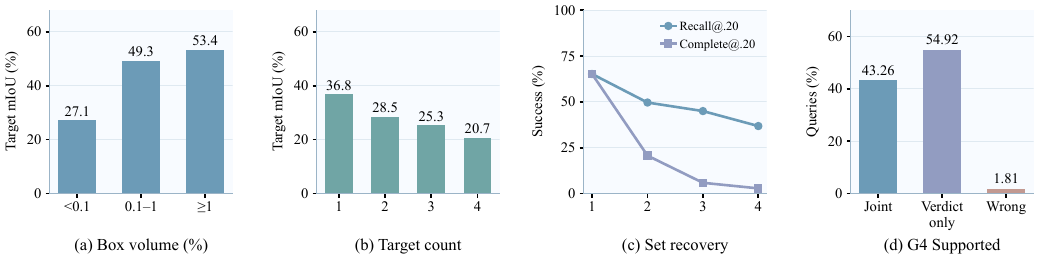}
\caption{\textbf{Residual errors after SFT.} (a) G1--G3 target mIoU by relative GT box volume (\% of input). (b) G1 target mIoU by target count. (c) G1 lesion-level Recall@.20 and query-level Complete@.20. (d) Outcomes on 386 G4 Supported queries. Joint success requires a correct verdict and Complete@.50.}
\label{fig:lesion-strata}
\end{figure}

\begin{figure}[!t]
\centering
\includegraphics[width=\linewidth]{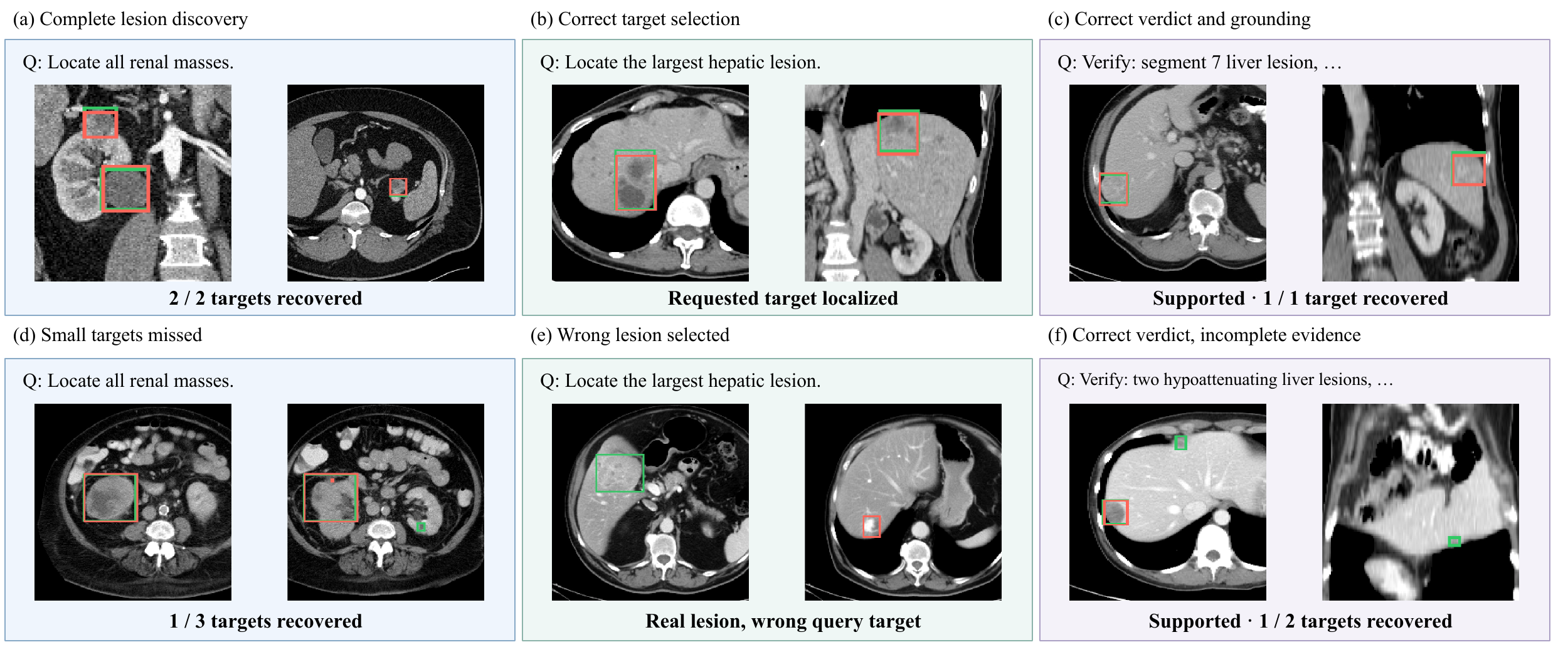}
\caption{\textbf{Qualitative grounding successes and failures.} Archived SFT examples contrast discovery (a,d), target selection (b,e), and verdict--grounding consistency (c,f). Green: requested GT; red: predictions. Recovery requires one-to-one matched 3D IoU $\geq0.50$. In (d), two small targets are missed (one shown); (e) localizes an unrequested lesion; (f) gives a correct verdict but recovers only one of two targets. Crops vary in magnification; queries are abbreviated.}
\label{fig:qualitative}
\end{figure}

\subsection{Main Grounding Results}
\paragraph{LeGend supervision establishes strong lesion grounding.}
LeGend-3D reaches 33.83\% G1--G3 target mIoU, compared with 0.05--4.22\% for models evaluated without LeGend supervision. This improves on Qwen3-VL-8B's 0.41\% by 33.42 percentage points (patient-bootstrap 95\% CI: 32.16--34.70). M3D + SFT reaches 2.93\%, with its strongest scores on report-linked tasks. The evaluated models include systems trained for organ grounding or lesion-related question answering; Under their model-specific input protocols, these models still achieve low lesion-level overlap.

\subsection{Complete Lesion Discovery and Evidence Grounding}
\paragraph{Improved localization leaves incomplete lesion discovery.}
On G1 multi-lesion queries, LeGend-3D achieves 45.22\% target Recall@.20 but only 13.92\% Complete@.20 (Figure~\ref{fig:lesion-strata}(c)). For four targets, recall is 36.81\% and complete recovery falls to 2.78\% (3/108 queries). Among 637 failed multi-lesion queries, 554 (86.97\%) contain at least one target without a positive-overlap paired prediction. These gaps motivate set-level evaluation and identify missed targets as a major failure mode even at a coarse threshold. Figure~\ref{fig:qualitative}(d) illustrates a G1 example in which the large lesion is recovered but two smaller targets are missed.

\paragraph{Correct verdicts outpace complete spatial grounding.}
Across all 386 Supported queries, verdict accuracy reaches 98.19\%, while correct verdicts accompanied by Complete@.50 reach only 43.26\% (167/386; Figure~\ref{fig:lesion-strata}(d)). Another 54.92\% receive a correct verdict but fail the spatial criterion. M3D + SFT and LeGend-3D have similar G4 verdict BA (97.23\% and 97.87\%), yet their Supported joint success rates are 9.33\% and 43.26\%. Similar verdict accuracy thus conceals differences in spatial evidence quality; Figure~\ref{fig:qualitative}(c,f) illustrates complete and incomplete grounding of correct verdicts.

\paragraph{LeGend-3D improves localization and completeness over nnDetection.}
\begin{table}[!tb]
\caption{\textbf{Detection comparison and anatomy transfer.} G1 uses target mIoU, recall (R), precision (P), and strict completeness over all queries (C$_{\mathrm{all}}$) and multi-lesion queries (C$_{\mathrm{multi}}$), with matching at IoU 0.50. Bone uses single-box mIoU for designated-target localization. Scores are percentages.}
\label{tab:g1-cross-paradigm}
\centering
\begingroup
\small
\setlength{\tabcolsep}{3pt}
\renewcommand{\arraystretch}{1.12}
\begin{adjustbox}{max width=\columnwidth}
\begin{tabular}{@{}lcccccc@{}}
\toprule
& \multicolumn{5}{c}{G1 (2,152 queries)} & Bone (795) \\
\cmidrule(lr){2-6}\cmidrule(l){7-7}
Method & mIoU & R@.50 & P@.50 & C$_{\mathrm{all}}$@.50 & C$_{\mathrm{multi}}$@.50 & mIoU \\
\midrule
Qwen3-VL-8B (Base) & 0.48 & 0.00 & 0.00 & 0.00 & 0.00 & 0.65 \\
nnDetection & 26.81 & 28.09 & 15.53 & 5.67 & 1.76 & 0.71 \\
\legendrowcolor{E8F2FF}
LeGend-3D (SFT) & \textbf{30.45} & \textbf{31.50} & \textbf{32.76} & \textbf{26.91} & \textbf{5.81} & \textbf{15.09} \\
\bottomrule
\end{tabular}%
\end{adjustbox}\par
\endgroup

\end{table}

We compare nnDetection~\citep{baumgartner2021nndetection} and LeGend-3D on the same 2,152 G1 queries and 3,314 targets, filtering detector predictions at confidence 0.5 (Table~\ref{tab:g1-cross-paradigm}). LeGend-3D achieves 30.45\% target mIoU versus 26.81\% for nnDetection, and 26.91\% versus 5.67\% overall G1 Complete@.50. On multi-lesion queries, mIoU (25.71\% versus 25.73\%) and Recall@.50 (26.71\% versus 26.76\%) are nearly identical. LeGend-3D has higher Precision@.50 (28.62\% versus 19.36\%), with multi-lesion Complete@.50 of 5.81\% versus 1.76\%. At this operating point, the multi-lesion advantage is primarily in controlling extra predictions, with target recovery remaining a shared difficulty.

\subsection{Query Selection and Target Difficulty}
\paragraph{Localization and query-specific selection can diverge.}
We pair 1,375 organ-matched G1 and G2/G3 queries on the same recorded CT input, with the selective target set a strict subset of the G1 inventory. Selective-query predictions achieve 56.29\% Complete@.20. In 11.20\% of pairs, a selective-query prediction matches an annotated instance outside the requested set at IoU $\geq0.20$ under one-to-one matching to the G1 inventory. Such predictions identify genuine lesions but fail to follow the query: a box can overlap a lesion in the organ inventory while selecting the wrong target. Shared instance identities distinguish this query-conditioning failure from failure to localize a lesion, a distinction that organ-level lesion detection alone would not reveal. The pairs predominantly concern G2 (1,359); pairing rules and mask-audited examples, including alternative interpretations of \emph{largest}, appear in the supplement.

\paragraph{Small- and multi-target deficits persist after composition adjustment.}
Figure~\ref{fig:lesion-strata}(a,b) shows lower overlap for small and multiple targets: target mIoU is 27.11\% for boxes below 0.1\% of the processed input volume, compared with 49.31\% and 53.37\% for the two larger bins; G1 mIoU falls from 36.82\% for one target to 20.69\% for four. Common-support comparisons adjust for source, task, anatomy, and target composition (Table~\ref{tab:composition-controlled}). The small-target overlap deficit remains 25.00 points after adjustment; within G1, the single--multiple gap remains 8.63 points after accounting for source, organ, and mean target size. Supplementary checks also find lower positive-overlap coverage for small targets and lower individual-target Recall@.20 for multi-target queries. Both adjusted-gap confidence intervals exclude zero: within common support, measured composition does not fully explain these deficits. Small-target localization and recovery in multi-target queries therefore remain challenges beyond differences in the measured source, anatomy, and task composition.
\begin{table}[!tb]
\centering
\small
\setlength{\tabcolsep}{3pt}
\caption{\textbf{Composition-adjusted SFT overlap.} IoUs follow the listed group order; deficits are reference minus harder group, scaled by 100. Size uses target occurrences; count uses query-mean IoU, adjusted for source and organ (+ size: mean target size). Full strata and support counts are in the supplement.}
\label{tab:composition-controlled}
\begin{adjustbox}{max width=\columnwidth}
\begin{tabular}{@{}lcc@{}}
\toprule
\legendrowcolor{E8F2FF}
\textbf{Comparison} & \textbf{Adjusted IoU} & \textbf{Deficit [95\% CI]} \\
\midrule
Larger vs small & 53.09 / 28.09 & 25.00 [22.53, 27.40] \\
Single vs multi & 39.01 / 27.56 & 11.45 [8.34, 14.56] \\
Single vs multi (+ size) & 37.75 / 29.12 & 8.63 [5.54, 11.62] \\
2 vs 3--4 (+ size) & 32.09 / 24.52 & 7.58 [4.05, 11.09] \\
\bottomrule
\end{tabular}
\end{adjustbox}
\end{table}

These residual size and count deficits motivate direct spatial feedback for lesion-set refinement.

\begin{table}[!tb]
\centering
\small
\setlength{\tabcolsep}{2.5pt}
\caption{\textbf{Set-GRPO on small and multiple lesions.} Scores (\%) at IoU 0.50 on 1,608 G1 queries: 2,402 small targets and 740 multi-target queries (overlapping groups). Complete denotes strict set recovery. Parentheses give changes from SFT in percentage points before rounding (green/red: increase/decrease).}
\label{tab:ablations}
\begin{adjustbox}{max width=\columnwidth}
\begin{tabular}{@{}lrrrr@{}}
\toprule
 & Small-target & \multicolumn{3}{c}{Multi-target} \\
\cmidrule(lr){2-2}\cmidrule(l){3-5}
Method & Recall$\uparrow$ & Precision$\uparrow$ & F1$\uparrow$ & Complete$\uparrow$ \\
\midrule
SFT & 23.40 & 28.62 & 27.63 & 5.81 \\
Cont. SFT & 23.11\,{\scriptsize\textcolor[HTML]{B65353}{$(-0.29)$}} & 27.91\,{\scriptsize\textcolor[HTML]{B65353}{$(-0.71)$}} & 27.10\,{\scriptsize\textcolor[HTML]{B65353}{$(-0.53)$}} & 6.22\,{\scriptsize\textcolor[HTML]{39845A}{$(+0.41)$}} \\
MedLoc-R1 & 23.48\,{\scriptsize\textcolor[HTML]{39845A}{$(+0.08)$}} & 29.04\,{\scriptsize\textcolor[HTML]{39845A}{$(+0.42)$}} & 28.00\,{\scriptsize\textcolor[HTML]{39845A}{$(+0.36)$}} & 5.95\,{\scriptsize\textcolor[HTML]{39845A}{$(+0.14)$}} \\
UniVG-R1 & 23.23\,{\scriptsize\textcolor[HTML]{B65353}{$(-0.17)$}} & 28.83\,{\scriptsize\textcolor[HTML]{39845A}{$(+0.21)$}} & 27.79\,{\scriptsize\textcolor[HTML]{39845A}{$(+0.15)$}} & 5.68\,{\scriptsize\textcolor[HTML]{B65353}{$(-0.14)$}} \\
\legendrowcolor{E8F2FF}
Set-GRPO & \textbf{23.94}\,{\scriptsize\textcolor[HTML]{39845A}{$(+0.54)$}} & \textbf{29.81}\,{\scriptsize\textcolor[HTML]{39845A}{$(+1.19)$}} & \textbf{28.63}\,{\scriptsize\textcolor[HTML]{39845A}{$(+1.00)$}} & \textbf{6.62}\,{\scriptsize\textcolor[HTML]{39845A}{$(+0.81)$}} \\
\bottomrule
\end{tabular}
\end{adjustbox}
\end{table}

\newpage
\subsection{Lesion-Set Refinement with Set-GRPO}
\begin{wrapfigure}{r}{0.5\textwidth}
\centering
\includegraphics[width=\linewidth,trim=0 108bp 0 0,clip]{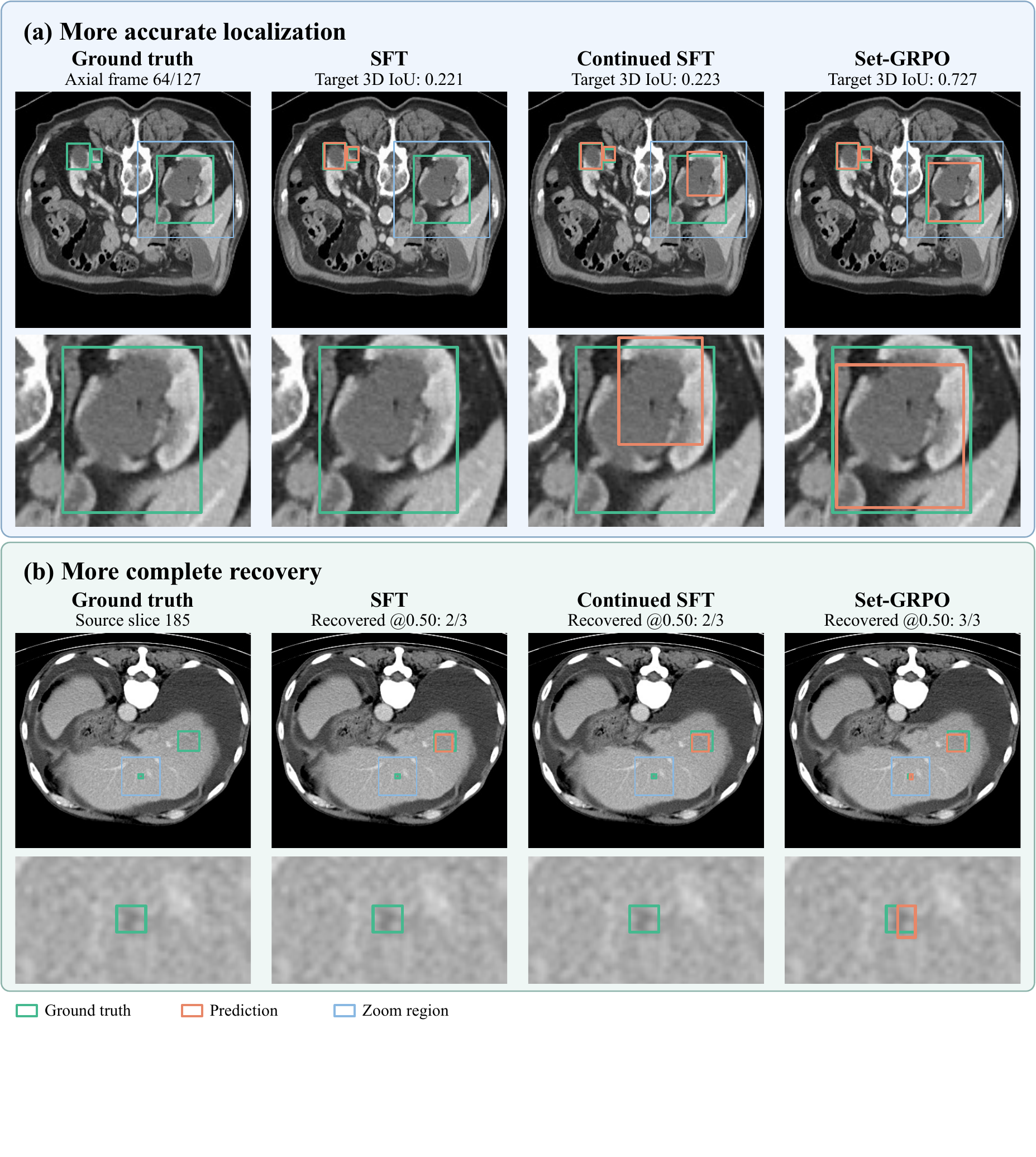}
\caption{\textbf{Lesion refinement with Set-GRPO.} Selected G1 examples show (a) improved localization and (b) recovery of a lesion missed by SFT and continued SFT. Green/orange: GT/predictions; blue: zoom regions. Recovery uses full 3D IoU at 0.50.}
\label{fig:set-grpo-qualitative}
\end{wrapfigure}

We compare Set-GRPO with SFT, continued SFT, and MedLoc-R1 and UniVG-R1 on 1,608 G1 queries containing small or multiple targets. This subset contains all 740 multi-target G1 queries and 868 single-target queries with small lesions. Small-target metrics cover 2,402 GT occurrences with normalized box volume below 0.1\%. All post-training methods start from the same SFT checkpoint and run for 200 additional updates. Configurations and paired recovery--loss counts appear in the supplement.

\paragraph{Spatial feedback improves targeted recovery.}
Set-GRPO improves small-target recall from 23.40\% to 23.94\% and multi-target F1 from 27.63\% to 28.63\% (Table~\ref{tab:ablations}). Both multi-target precision and recall increase. Strict complete recovery rises from 43 to 49 of 740 queries (5.81\% to 6.62\%). Set-GRPO obtains the highest scores on all four reported metrics among the compared post-training methods. Figure~\ref{fig:set-grpo-qualitative} illustrates two complementary outcomes: refining an imprecise box and recovering a previously missed lesion.

\subsection{Transfer and Adaptation}

\paragraph{Designated-target anatomy transfer.}
Bone lesions are excluded from LeGend grounding training; we evaluate 795 designated-target queries (Table~\ref{tab:g1-cross-paradigm}). LeGend-3D reaches 15.09\% single-box mIoU, compared with 0.65\% for Base and 0.71\% for nnDetection. This setting evaluates localization of a designated lesion; the detector returns its highest-confidence candidate, and MLLM responses must contain exactly one valid box. Input coverage and the Bone protocol are described in the supplement.

\begin{wraptable}{r}{0.5\textwidth}
\centering
\caption{\textbf{Adaptation to organ grounding on M3D-Seg (AbdomenCT-1K).}
Both models use vision-side adaptation; M3D-LaMed uses the unlocked-vision setting in Fig.~4 of \citet{bai2024m3d}.
Green parentheses give gains over M3D-LaMed in percentage points.
Mean overlap follows the M3D enclosing-box definition; Acc@.20 uses overlap strictly above 0.20.}
\label{tab:abdomenct1k-grounding}
\begingroup
\small
\setlength{\tabcolsep}{3pt}
\renewcommand{\arraystretch}{1.12}
\begin{adjustbox}{max width=\linewidth}
\begin{tabular}{@{}lrr@{}}
\toprule
Model & Mean overlap $\uparrow$ & Acc@.20 $\uparrow$ \\
\midrule
M3D-LaMed & 49.66 & 94.25 \\
\legendrowcolor{E8F2FF}
LeGend-3D & \textbf{76.49}\,{\scriptsize\textcolor[HTML]{39845A}{$(+26.83)$}} & \textbf{98.50}\,{\scriptsize\textcolor[HTML]{39845A}{$(+4.25)$}} \\
\bottomrule
\end{tabular}
\end{adjustbox}
\endgroup
\end{wraptable}

\paragraph{Adaptation to external organ grounding.}

We compare fine-tuned LeGend-3D and M3D-LaMed on 799 organ queries from M3D-Seg's AbdomenCT-1K test split~\citep{bai2024m3d}. Under the M3D enclosing-box overlap metric, LeGend-3D obtains 76.49\% mean overlap and 98.50\% Acc@.20, compared with 49.66\% and 94.25\% for M3D-LaMed (Table~\ref{tab:abdomenct1k-grounding}). See the supplement for scoring and input details.

\section{Conclusion}
\label{sec:conclusion}
LeGend-Bench unifies complete organ-scoped lesion discovery and evidence-grounded verification through shared lesion-instance annotations. LeGend-3D outperforms the evaluated MLLMs and surpasses nnDetection in overall localization and complete-set recovery on the shared discovery cohort. Set-GRPO further improves small- and multi-target recovery. Joint evaluation reveals incomplete discovery, query-selection errors, and a gap between correct judgments and complete spatial evidence.

\section*{LLM Usage Statement}
OpenAI Codex and ChatGPT were used to assist with manuscript drafting, restructuring, English-language editing, and reviewer-style feedback; related-work organization; code development and refinement; analysis of recorded experimental outputs; and plotting code and figure layouts. Alibaba Qwen was used for reviewer-style feedback and to assist report-to-instance association during benchmark construction, as described in the data pipeline. These tools supported iterative refinement of research ideas, experimental analyses, and their presentation under author direction. The authors reviewed and revised tool-assisted text, code, and analyses and remain responsible for validating their accuracy. All research decisions, experiments, result interpretation, and final manuscript content remain the responsibility of the authors.

\bibliographystyle{assets/legend}
\bibliography{references}
\clearpage
\section*{Supplementary Material}
\newcommand{\suppTableStyle}{%
  \small
  \setlength{\tabcolsep}{4pt}%
  \renewcommand{\arraystretch}{1.12}%
}

\appendix
\setcounter{figure}{0}
\setcounter{table}{0}
\renewcommand{\thefigure}{S\arabic{figure}}
\renewcommand{\thetable}{S\arabic{table}}
\def\theHfigure{supp.\arabic{figure}}
\def\theHtable{supp.\arabic{table}}
\noindent This supplement provides construction and quality-control details, evaluation and training protocols, additional grounding analyses, Set-GRPO diagnostics, and anatomical transfer settings.

\section{Dataset Sources and Construction}
\label{sec:construction-details}
\begin{figure}[!t]
\centering
\includegraphics[width=\textwidth]{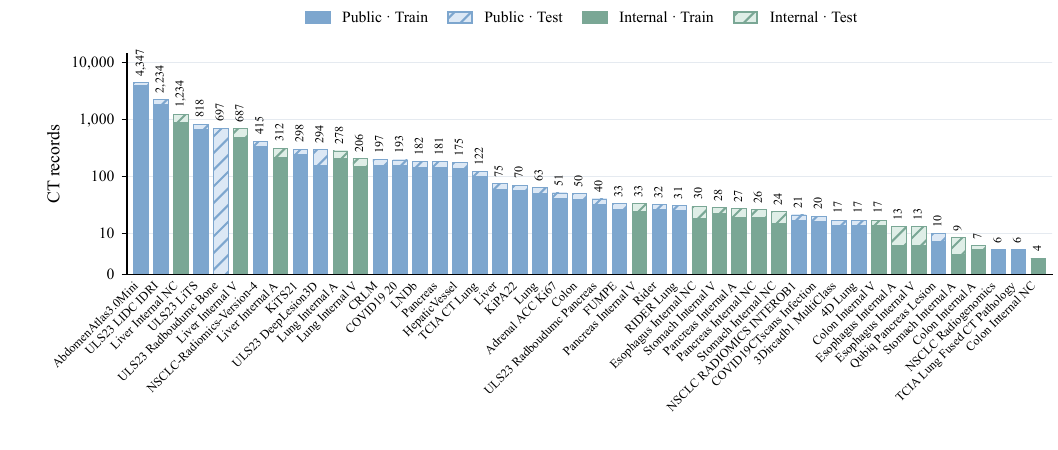}
\caption{\textbf{CT records by source.} Sources are ordered by retained record count. Stacks separate training and test records; blue and sage distinguish public and internal sources. Counts include the designated-target Bone test set (13,643 records in total).}
\label{fig:source-ct}
\end{figure}

\begin{figure}[!t]
\centering
\includegraphics[width=\textwidth]{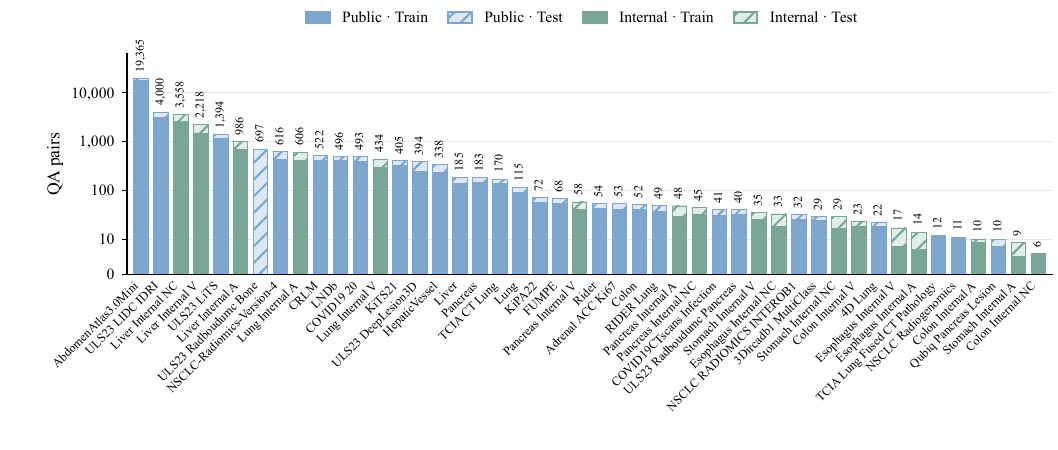}
\caption{\textbf{QA pairs by source.} Sources are independently ordered by QA count (38,047 pairs in total), with the same visual encoding as Figure~\ref{fig:source-ct}.}
\label{fig:source-qa}
\end{figure}

\paragraph{Sources and annotation provenance.}
LeGend-Bench contains 13,643 organ-scoped CT records and 38,047 QA pairs, including 10,695 records from public datasets and 2,948 internal records. The eight-organ core contributes 12,848 records and 37,252 QA pairs; designated-target Bone evaluation adds 795 test records and QA pairs. The 9,900 public records in the eight-organ core comprise 4,347 from AbdomenAtlas3.0Mini and 5,553 from other public sources. These counts refer to organ-scoped records, not unique scans or patients. Figures~\ref{fig:source-ct} and~\ref{fig:source-qa} show source and split composition, with source URLs in Table~\ref{tab:source-links}.

Public-source lesion labels come from the contributing datasets' released annotations, including the Medical Segmentation Decathlon~\citep{antonelli2022msd}, ULS23~\citep{degrauw2024uls23}, and AbdomenAtlas 3.0~\citep{bassi2025radgpt}. Private-source masks are produced automatically and manually reviewed; human review also forms part of lesion bounding-box filtering. Automated construction checks additionally enforce CT--mask alignment, consistent instance identities, and query--target agreement within the specified organ.


\begin{table}[!t]
\suppTableStyle
\caption{\textbf{Public-source URLs.} Sources sharing a release portal are grouped. $^{*}$The TCIA CT Lung derivative has no resolved collection-level mapping; its link opens the TCIA directory. QUBIQ links to the challenge portal.}
\label{tab:source-links}
\centering
\begingroup
\begin{tabular}{@{}p{0.255\textwidth}p{\dimexpr0.745\textwidth-8pt\relax}@{}}
\toprule
Source & URL \\
\midrule
AbdomenAtlas3.0Mini~\citep{bassi2025radgpt} & \href{https://huggingface.co/datasets/AbdomenAtlas/AbdomenAtlas3.0Mini}{\nolinkurl{https://huggingface.co/datasets/AbdomenAtlas/AbdomenAtlas3.0Mini}} \\
MSD subsets~\citep{antonelli2022msd} & \href{https://medicaldecathlon.com/dataaws/}{\nolinkurl{https://medicaldecathlon.com/dataaws/}} \\
ULS23 subsets~\citep{degrauw2024uls23} & \href{https://github.com/DIAGNijmegen/ULS23}{\nolinkurl{https://github.com/DIAGNijmegen/ULS23}} \\
KiTS21~\citep{kits21} & \href{https://github.com/neheller/kits21}{\nolinkurl{https://github.com/neheller/kits21}} \\
KiPA22~\citep{kipa22} & \href{https://kipa22.grand-challenge.org/}{\nolinkurl{https://kipa22.grand-challenge.org/}} \\
Adrenal ACC--Ki67~\citep{tciaadrenalaccki67seg} & \href{https://www.cancerimagingarchive.net/collection/adrenal-acc-ki67-seg/}{\nolinkurl{https://www.cancerimagingarchive.net/collection/adrenal-acc-ki67-seg/}} \\
4D Lung~\citep{tcia4dlung} & \href{https://www.cancerimagingarchive.net/collection/4d-lung/}{\nolinkurl{https://www.cancerimagingarchive.net/collection/4d-lung/}} \\
RIDER Lung / Rider~\citep{tciariderlungct} & \href{https://www.cancerimagingarchive.net/collection/rider-lung-ct/}{\nolinkurl{https://www.cancerimagingarchive.net/collection/rider-lung-ct/}} \\
NSCLC Radiomics~\citep{tciansclcradiomics} & \href{https://www.cancerimagingarchive.net/collection/nsclc-radiomics/}{\nolinkurl{https://www.cancerimagingarchive.net/collection/nsclc-radiomics/}} \\
TCIA CT Lung$^{*}$ & \href{https://www.cancerimagingarchive.net/browse-collections/}{\nolinkurl{https://www.cancerimagingarchive.net/browse-collections/}} \\
NSCLC Interobserver~\citep{tciansclcradiomicsinterobserver1} & \href{https://www.cancerimagingarchive.net/collection/nsclc-radiomics-interobserver1/}{\nolinkurl{https://www.cancerimagingarchive.net/collection/nsclc-radiomics-interobserver1/}} \\
Lung Fused CT--Pathology~\citep{tcialungfusedctpathology} & \href{https://www.cancerimagingarchive.net/collection/lung-fused-ct-pathology/}{\nolinkurl{https://www.cancerimagingarchive.net/collection/lung-fused-ct-pathology/}} \\
NSCLC Radiogenomics~\citep{tciansclcradiogenomics} & \href{https://www.cancerimagingarchive.net/collection/nsclc-radiogenomics/}{\nolinkurl{https://www.cancerimagingarchive.net/collection/nsclc-radiogenomics/}} \\
CRLM~\citep{tciacolorectallivermetastases} & \href{https://portal.imaging.datacommons.cancer.gov/collections/colorectal_liver_metastases/}{\nolinkurl{https://portal.imaging.datacommons.cancer.gov/collections/colorectal_liver_metastases/}} \\
3Dircadb1 & \href{https://www.ircad.fr/research/data-sets/liver-segmentation-3d-ircadb-01/}{\nolinkurl{https://www.ircad.fr/research/data-sets/liver-segmentation-3d-ircadb-01/}} \\
QUBIQ pancreas lesion & \href{https://qubiq21.grand-challenge.org/}{\nolinkurl{https://qubiq21.grand-challenge.org/}} \\
FUMPE~\citep{masoudi2018fumpe} & \href{https://figshare.com/collections/FUMPE/4107803/1}{\nolinkurl{https://figshare.com/collections/FUMPE/4107803/1}} \\
COVID19CTscans Infection~\citep{ma2020covid} & \href{https://zenodo.org/records/3757476}{\nolinkurl{https://zenodo.org/records/3757476}} \\
COVID19 20 & \href{https://covid-segmentation.grand-challenge.org/}{\nolinkurl{https://covid-segmentation.grand-challenge.org/}} \\
LNDb~\citep{pedrosa2019lndb} & \href{https://lndb.grand-challenge.org/Data/}{\nolinkurl{https://lndb.grand-challenge.org/Data/}} \\
\bottomrule
\end{tabular}
\endgroup
\end{table}

\paragraph{Identity and spatial harmonization.}
Source adapters check duplicates using available cross-source identifiers and image fingerprints. CT and aligned masks are reoriented to RAS+ through axis permutation and flipping. The in-plane crop follows body bounds with a 10\,mm margin; the axial extent follows the organ mask with a 30\,mm margin or retains full depth for predefined sources. Crops are resized to $256\times256\times128$, using linear interpolation for CT and nearest-neighbor interpolation for masks. Recorded transforms link processed coordinates to source annotations.

\paragraph{Lesion instances and target selection.}
We identify components within source mask labels using 6-connectivity and discard isolated one-voxel components. Components of two to eight voxels are flagged, and a lone tiny component is removed when a larger component is present. After resizing, an instance must span at least two voxels on each of two axes. Retained instances receive identifiers and normalized 3D boxes. G1 includes one to four retained lesions. G2 Largest requires a unique maximum in mask voxel count, with box volume as a fallback. Anatomical descriptions require at least 80\% lesion overlap with the best subregion and a 25-percentage-point margin over the next candidate. Ambiguous selections are excluded from the affected tasks.

\paragraph{Language--instance consistency.}
Queries select targets through attributes or explicit finding--instance associations. In AbdomenAtlas3.0Mini, reported lesion counts must agree with retained instances, and conflicts in comparable sizes or locations are rejected. Rule-resolved report associations are retained directly; Qwen-assisted extractions for eligible unresolved cases must satisfy the same alignment constraints. Remaining unresolved associations are excluded. G4 Refuted claims include controlled perturbations of verified lesion counts; their empty target sets encode claim rejection even when lesions are present.

\paragraph{Construction and split checks.}
Table~\ref{tab:quality-evidence} separates record-level preprocessing, task-generation omissions, and split checks. Task omissions are counted per generation attempt. Train and test partitions share no recorded patient IDs, record keys, or QA IDs; identity checks use available identifiers. The final SFT archive matches the complete set of 6,340 core test query IDs, prompts, tasks, subtypes, and target boxes. Bone evaluation is detailed in Section~\ref{sec:supp-transfer}.
\begin{table}[!t]
\suppTableStyle
\caption{\textbf{Construction and split checks.} Record counts refer to the eight-organ core. Task omissions count generation attempts, so one CT can contribute to multiple attempts. These are automated checks.}
\label{tab:quality-evidence}
\centering
\begin{tabular}{@{}p{0.73\columnwidth}r@{}}
\toprule
Check / outcome & Count \\
\midrule
\multicolumn{2}{@{}l}{\textit{CT-record processing}} \\
Input organ-scoped records & 12,966 \\
Retained after preprocessing & 12,848 \\
Rejected during preprocessing & 118 \\
\midrule
\multicolumn{2}{@{}l}{\textit{Queries omitted during task construction}} \\
G2: no unique anatomical subregion assignment & 7,299 \\
G1: target count outside the eligible range (1--4) & 1,858 \\
G2: tied largest-lesion selection & 10 \\
\midrule
\multicolumn{2}{@{}l}{\textit{Recorded identity checks}} \\
Patient IDs shared between train and test & 0 \\
Record keys shared between train and test & 0 \\
QA IDs shared between train and test & 0 \\
Records without a patient identifier & 0 \\
\bottomrule
\end{tabular}
\end{table}

\section{Evaluation Protocols and Baseline Adaptations}
\label{sec:supp-evaluation}
\subsection{Spatial Matching and Set-Level Success}
Let $B$ and $G$ denote predicted and ground-truth box sets. We maximize summed 3D intersection-over-union under one-to-one matching. Unmatched targets contribute zero to target mIoU. Recall and precision count matched pairs reaching the stated threshold and divide by the target and prediction counts, respectively. Complete@$\tau$ additionally requires valid output, equal predicted and target cardinalities, and a qualifying match for every target. Missing predictions remain failures in the evaluation denominator. Targets repeated across queries are counted as separate occurrences.

\subsection{Verdict and Joint Scoring}
The fixed verdict parser accepts explicit Supported/Refuted and yes/no labels, including standalone labels, verdict fields, and direct verdict/claim/finding statements. Yes maps to Supported and no to Refuted. Conflicting verdicts and unfinished thinking are unknown and count as incorrect in the full class denominators. A readable verdict is scored independently of box validity. Balanced accuracy averages Supported and Refuted accuracy. Supported joint success requires a correct verdict and Complete@.50; Refuted joint success requires a correct verdict and valid empty output. Empty targets receive no artificial IoU score.

\subsection{Baseline Input and Output Routes}
Baselines retain the volumetric, video, or slice-based input route documented for the evaluated model. Direct routes produce normalized 3D boxes, whereas aggregation routes convert slice-wise boxes into 3D candidates before scoring. Fixed axis and coordinate transforms map predictions to the shared evaluation space before ground-truth matching. Protocol-specific behavior is described in Section~\ref{sec:supp-diagnostics}.

\begin{table}[!t]
\suppTableStyle
\caption{\textbf{Input and output routes for the main grounding comparison.} Counts concern G1--G3 inputs. Slice routes process axial images independently before 3D aggregation; token limits are per call. G4-specific prompts and parsing are described separately.}
\label{tab:supp-baseline-protocols}
\centering
\begin{adjustbox}{max width=\linewidth}
\begin{tabular}{@{}lllll@{}}
\toprule
Model & Input route & Axial coverage & Coordinate output & Token limit \\
\midrule
Qwen3-VL-2B/4B/8B (Direct) & Axial video & 128 frames (8 fps) & Direct 3D boxes & 512 tokens \\
Qwen3-VL-8B (Agg.) & Slice-wise & All 128 slices & 2D boxes to 3D tracks & 1,024 tokens/slice \\
InternVL3.5-8B & Slice-wise ($448\times448$) & All 128 slices & $[0,1000]$ 2D boxes & 1,024 tokens/slice \\
LocateAnything-3B & Native image grounding & All 128 slices & Native boxes to 3D tracks & 1,024 tokens/slice \\
M3D-Phi-4B / LaMed-Llama-2-7B & Native 3D volume & $32\times256\times256$ grid & Native 3D boxes & 512 tokens \\
Lingshu-7B & Slice-wise & All 128 slices & $[0,1000]$ 2D boxes & 1,024 tokens/slice \\
MedGemma-1.5-4B & Slice-wise & 64 selected slices & 2D boxes to 3D tracks & 1,024 tokens/slice \\
Hulu-Med & Slice-wise ($252\times252$) & All 128 slices & Native 2D boxes to 3D tracks & 1,024 tokens/slice \\
Fleming-VL & Slice-wise ($448\times448$) & All 128 slices & $[0,1]$ 2D boxes ($\times 1{,}000$) & 1,024 tokens/slice \\
RadSight-4B/8B & Adapted native 3D input & Volumetric input & Normalized 3D boxes & 512 tokens \\
LeGend-3D & Axial video & At most 128 frames & Direct $[0,1000]$ 3D boxes & 256 tokens \\
\bottomrule
\end{tabular}
\end{adjustbox}
\end{table}

Table~\ref{tab:supp-baseline-protocols} records the evaluated routes for Qwen3-VL~\citep{bai2025qwen3vl}, InternVL3.5~\citep{wang2025internvl35}, LocateAnything~\citep{wang2026locateanything}, M3D~\citep{bai2024m3d}, Lingshu~\citep{xu2025lingshu}, MedGemma 1.5~\citep{sellergren2026medgemma15}, Hulu-Med~\citep{jiang2025hulumed}, Fleming-VL~\citep{shu2025flemingvl}, and RadSight~\citep{liu2026radsight}. InternVL and Fleming use one $448\times448$ tile per slice. Fleming coordinates are multiplied by 1,000 before common scoring. The 5,465-query slice audits for InternVL, LocateAnything, Lingshu, Hulu-Med, and Fleming contain no recorded inference or slice-call errors; output validity is assessed separately. MedGemma's 64-slice evaluation combines 4,700 queries reusing selected outputs from the 128-slice run and 765 queries inferred directly at 64 slices. These are input/inference checks, not measures of localization accuracy.

For M3D, the recorded grounding prompt wraps the task description as ``Description: \{description\} Please answer and find it by box based on the above description.'' Model-native processors construct the 3D tensor. Slice aggregation links candidates across consecutive slices at 2D IoU 0.25, retaining singleton tracks and collapsing exact duplicate 2D boxes; the main comparison fixes this linking threshold. Slice-level normalized coordinates and axial positions are converted to the shared 3D coordinate system before target matching.

\paragraph{Detector operating point.}
nnDetection~\citep{baumgartner2021nndetection} is evaluated on the same 2,152 G1 queries and 3,314 targets as LeGend-3D, retaining predictions at confidence 0.5. All-query strict completeness and multi-target strict completeness use separate denominators of 2,152 and 740. Bone uses the highest-confidence candidate without an additional selection threshold. The returned detector results and the designated-target Bone protocol are reported separately from the MLLM input conversions.

\subsection{Task Prompts and Answer Contract}
\label{sec:supp-prompts}
The task constructors use the templates below. Braced terms are substituted with the record's organ, lesion name, finding, report, or claim. The G1 single/multiple templates use singular/plural wording; the multi-target query does not disclose the exact lesion count. Report-linked queries request the referenced instances, not all lesions visible elsewhere in the volume. Model-specific wrappers retain the corresponding native input interface.

\begin{table}[!t]
\suppTableStyle
\caption{\textbf{LeGend task-question templates.} Placeholders denote record-specific content. These are task-construction templates; model-specific formatting instructions may additionally specify JSON, box tokens, or natural answers.}
\label{tab:supp-prompts}
\centering
\begin{tabular}{@{}ll@{}}
\toprule
Task & Question template \\
\midrule
G1 single & Locate the \{target\} in the \{organ\} on this CT volume. \\
G1 multiple & Locate all \{targets\} in the \{organ\} on this CT volume. \\
G2 Largest & Locate the largest \{target\} in the \{organ\} on this CT volume. \\
G2 Descriptive & Locate the \{target\} in \{descriptor\} on this CT volume. \\
G3 Finding & Locate the lesion described by the following finding: \{finding\} \\
G3 Report & For each lesion explicitly described in the following report: \{report\} \\
G4 Verify & Verify the following finding against the CT volume: \{claim\} \\
\bottomrule
\end{tabular}
\end{table}

The natural-answer contract asks for one flat $[x_1,y_1,z_1,x_2,y_2,z_2]$ box per requested target, normalized to $[0,1000]$. Coordinates $x$ and $y$ run left-to-right and top-to-bottom in the displayed axial image; $z$ runs from the first to the last input slice. Verification responses state Supported or Refuted and provide supporting boxes only for Supported. Finite coordinates must satisfy the stated bounds and have strictly increasing minimum/maximum corners. Predictions are scored in the common coordinate system without using GT to repair invalid geometry.
\subsection{Reporting Conventions}
\label{sec:display-notes}
In the main-paper dataset comparison, Report-linked includes mask-derived reports, Multi-target denotes multiple regions per referring expression, Discovery requires all eligible lesions in the queried organ, and Verification couples a claim verdict with spatial or empty-set output. Source counts retain their original units; LeGend counts organ-scoped records rather than unique scans or patients.

The stratified analyses use normalized GT box volume, with bins $<0.1\%$, $[0.1\%,1\%)$, and $\geq1\%$. Size analyses count target occurrences, including repeated appearances across queries. The G1 count analysis reports Recall@.20 and strict Complete@.20; G4 joint success uses IoU 0.50. Marginal strata can differ in task and source composition.

For post-training and organ-grounding comparisons, green and red denote increases and decreases from the stated reference, not statistical significance. Percentage-point differences are computed before rounding.

\section{Training and Inference Configurations}
\label{sec:supp-training}
\paragraph{LeGend-3D training and decoding.}

We use LoRA rank 32, scaling parameter 64, and dropout 0.05. SFT runs for 4,800 updates with effective batch size 32 under natural sampling, using AdamW~\citep{loshchilov2019adamw} with peak learning rate $10^{-4}$, cosine decay, and 3\% warmup. For grounding inference, Decord decodes the axial video at a requested 8 fps, with at most 128 frames and a configured 8,192-token video budget. Greedy generation is capped at 256 tokens.

\begin{table}[!t]
\suppTableStyle
\caption{\textbf{LeGend-3D SFT configuration.} Values describe the main SFT run; inference budgets are configured upper bounds.}
\label{tab:supp-sft-config}
\centering
\begin{tabular}{@{}ll@{}}
\toprule
Setting & Value \\
\midrule
Backbone & Qwen3-VL-8B-Instruct \\
Trainable adapters & Vision, aligner, and LLM LoRA \\
LoRA rank / scaling / dropout & 32 / 64 / 0.05 \\
Updates / effective batch size & 4,800 / 32 \\
Optimizer / peak learning rate & AdamW / $10^{-4}$ \\
Schedule / warmup & Cosine / 3\% \\
Maximum axial frames & 128 \\
Configured video-token budget & 8,192 \\
Generation / maximum tokens & Greedy / 256 \\
\bottomrule
\end{tabular}
\end{table}

The CT representation and coordinate normalization are shared across LeGend tasks. Coordinate targets are serialized for autoregressive training; the spatial scorer treats their order as irrelevant. In G4, verdict correctness and box-set correctness are evaluated separately before joint success is computed.

\paragraph{Optimization implementation.}
SFT uses eight distributed workers, per-device batch size one, and four gradient-accumulation steps, giving effective batch size 32. Both training and data seeds are 42. AdamW uses weight decay 0.1, $\beta_1=0.9$, $\beta_2=0.95$, $\epsilon=10^{-8}$, and maximum gradient norm 1.0. Training uses bfloat16 and Swift version 4.1.0.dev0~\citep{zhao2024swift}.

\section{Qualitative Grounding and Bone Transfer}
\label{sec:supp-qualitative}
\begin{figure}[!tp]
\centering
\includegraphics[width=\textwidth,height=0.88\textheight,keepaspectratio]{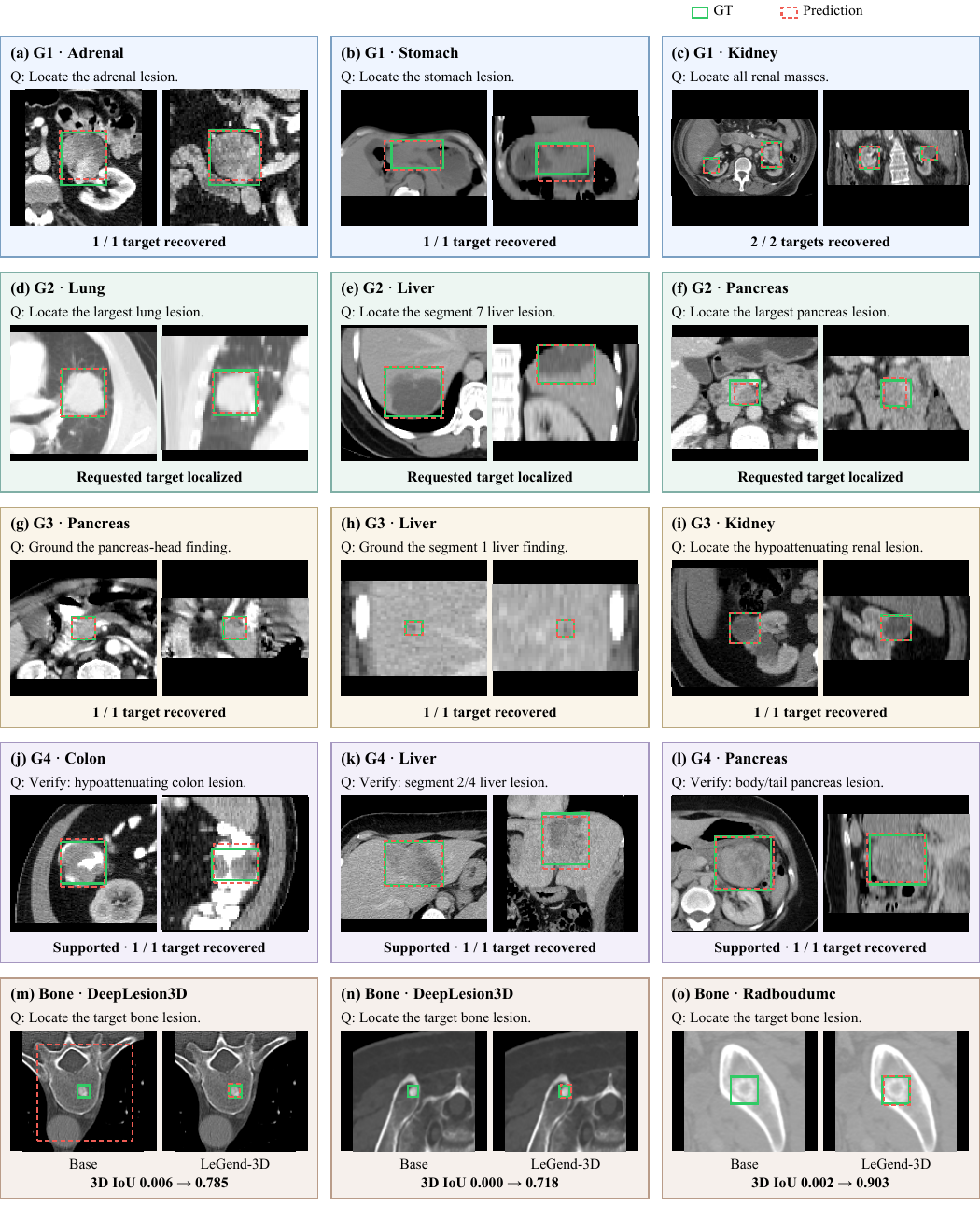}
\caption{\textbf{Selected grounding successes and Bone anatomy transfer.} Rows 1--4 show G1--G4 successes across seven organs, with axial and coronal views. Row 5 compares Base and LeGend-3D on identical evaluated axial slices of Bone inputs. GT boxes are solid green and predictions are dashed coral. Views are cropped around the target and SFT prediction; Bone comparisons share an identical crop, which can clip oversized Base boxes. The G1--G4 cases satisfy Complete@.50, with correct G4 verdicts; all three Bone predictions reach 3D IoU $\geq0.50$. Base in (n) returns no valid single box and scores zero. Questions are abridged.}
\label{fig:supp-success-cases}
\end{figure}

Figure~\ref{fig:supp-success-cases} shows query-conditioned grounding across G1--G4 and anatomical transfer to Bone lesions excluded from grounding training. Paired axial and coronal views show the recovered targets; the Bone examples compare Base and LeGend-3D on identical inputs. Bone evaluation is detailed in Section~\ref{sec:supp-transfer}.

\section{Additional Grounding Analyses}
\label{sec:supp-diagnostics}
\label{sec:additional-grounding-diagnostics}
\subsection{Anatomical Breakdown}
Table~\ref{tab:organ-performance} reports localization, target recall, and multi-lesion completeness across the eight training anatomies. It retains all G1--G3 queries and assigns zero overlap to unmatched targets. The organ-wise results complement the aggregate comparison by showing where grounding succeeds and where recovery remains difficult. Bone transfer is evaluated separately in Section~\ref{sec:supp-transfer}.
\begin{table}[!tp]
\suppTableStyle
\centering

\caption{\textbf{Performance by anatomical category.} G1--G3 target mIoU and Recall@.50 pool target occurrences, assigning unmatched targets zero IoU. Multi QA counts G1/Multi queries; C@.50 is strict Complete@.50 on those queries. -- indicates no G1/Multi queries. Values are percentages; task and source composition varies.}
\label{tab:organ-performance}
\begin{tabular}{@{}lrrrrrr@{}}
\toprule
Organ & QA & Targets & mIoU & R@.50 & \shortstack[r]{Multi\\QA} & C@.50 \\
\midrule
Adrenal & 12 & 14 & 63.60 & 78.57 & 2 & 0.00 \\
Colon & 34 & 39 & 9.23 & 2.56 & 4 & 0.00 \\
Esophagus & 29 & 38 & 12.89 & 10.53 & 5 & 0.00 \\
Kidney & 746 & 1,076 & 46.47 & 53.62 & 106 & 15.09 \\
Liver & 2,653 & 3,439 & 32.62 & 34.75 & 403 & 4.47 \\
Lung & 1,592 & 1,852 & 32.15 & 31.26 & 179 & 4.47 \\
Pancreas & 373 & 442 & 25.01 & 22.17 & 34 & 2.94 \\
Stomach & 26 & 39 & 5.97 & 2.56 & 7 & 0.00 \\
\midrule
\textbf{Overall} & 5,465 & 6,939 & 33.83 & 35.54 & 740 & 5.81 \\
\bottomrule
\end{tabular}
\end{table}

\subsection{Multi-Lesion Recovery and Error Types}
Table~\ref{tab:g1-complete-threshold} varies the required IoU while preserving one-to-one matching and exact set-size requirements. Complete recovery declines as target count increases at both thresholds, showing that multi-lesion difficulty persists under a more permissive overlap criterion.
\begin{table}[!t]
\suppTableStyle
\centering

\caption{\textbf{G1/Multi set recovery by target count.} Cells show success rates and numbers of complete queries.}
\label{tab:g1-complete-threshold}
\begin{tabular}{@{}lrrr@{}}
\toprule
Targets & Queries & Complete@.20 & Complete@.50 \\
\midrule
2 & 426 & 20.66\% (88) & 9.39\% (40) \\
3 & 206 & 5.83\% (12) & 1.46\% (3) \\
4 & 108 & 2.78\% (3) & 0.00\% (0) \\
\midrule
All & 740 & 13.92\% (103) & 5.81\% (43) \\
\bottomrule
\end{tabular}
\end{table}

We distinguish missed targets (no assigned positive-overlap prediction), poor localization (positive IoU below threshold), extra predictions (no assigned positive-overlap target), and output failures (inference, parsing, or coordinate errors). A zero-overlap pair contributes both a miss and an extra prediction; flags can co-occur. Table~\ref{tab:g1-failure-modes} shows that omissions remain prevalent when the overlap threshold is relaxed. Localization refinement and target recovery therefore address complementary errors.
\begin{table}[!t]
\suppTableStyle
\centering

\caption{\textbf{G1/Multi failure modes.} Counts and percentages of failed queries. Error flags can co-occur.}
\label{tab:g1-failure-modes}
\begin{tabular}{@{}lrr@{}}
\toprule
Error flag & IoU 0.20 ($n=637$) & IoU 0.50 ($n=697$) \\
\midrule
Missed target & 554 (86.97\%) & 554 (79.48\%) \\
Poor localization & 171 (26.84\%) & 433 (62.12\%) \\
Extra prediction & 491 (77.08\%) & 491 (70.44\%) \\
Output failure & 0 (0.00\%) & 0 (0.00\%) \\
\bottomrule
\end{tabular}
\end{table}

\subsection{Verification and Spatial Evidence}
Table~\ref{tab:g4-verdict-diagnostics} separates Supported and Refuted accuracy. Some models collapse to Refuted predictions, whereas others favor Supported; class-wise evaluation exposes behavior hidden by aggregate accuracy. Missing verdicts also affect performance when a model returns coordinates without an explicit judgment. Verdict and box validity are scored independently under the protocol in Section~\ref{sec:supp-evaluation}.
\begin{table}[t]
\suppTableStyle
\centering

\caption{\textbf{G4 class-wise verdict accuracy} (\%). All 386 Supported and 489 Refuted queries are retained; unparsed verdicts count as incorrect. Both Qwen3-VL-8B routes share the same video-based G4 verdict predictions. LocateAnything uses the joint-output diagnostic described in Section~\ref{sec:supp-diagnostics}.}
\label{tab:g4-verdict-diagnostics}
\begin{tabular}{@{}p{0.60\columnwidth}rr@{}}
\toprule
Model & Supported & Refuted \\
\midrule
Qwen3-VL-2B~\citep{bai2025qwen3vl} & 61.14 & 19.84 \\
Qwen3-VL-4B~\citep{bai2025qwen3vl} & 0.00 & 93.66 \\
Qwen3-VL-8B~\citep{bai2025qwen3vl} & 0.00 & 100.00 \\
Qwen3-VL-8B (Agg.)~\citep{bai2025qwen3vl} & 0.00 & 100.00 \\
InternVL3.5-8B~\citep{wang2025internvl35} & 0.00 & 100.00 \\
LocateAnything-3B~\citep{wang2026locateanything} & 0.00 & 0.00 \\
M3D-Phi-4B~\citep{bai2024m3d} & 0.00 & 0.00 \\
M3D-LaMed-Llama-2-7B~\citep{bai2024m3d} & 0.00 & 0.00 \\
Lingshu-7B~\citep{xu2025lingshu} & 93.78 & 48.47 \\
MedGemma-1.5-4B~\citep{sellergren2026medgemma15} & 14.77 & 0.00 \\
Hulu-Med~\citep{jiang2025hulumed} & 84.20 & 31.49 \\
Fleming-VL~\citep{shu2025flemingvl} & 97.93 & 14.72 \\
RadSight-4B~\citep{liu2026radsight} & 61.40 & 22.49 \\
RadSight-8B~\citep{liu2026radsight} & 98.96 & 14.31 \\
M3D-LaMed-Llama-2-7B + SFT~\citep{bai2024m3d} & 95.08 & 99.39 \\
LeGend-3D-8B (SFT) (ours) & 98.19 & 97.55 \\
\bottomrule
\end{tabular}
\end{table}

Supported target mIoU evaluates every annotated Supported target, including those accompanying incorrect verdicts. For Refuted queries, joint success requires both a correct judgment and a valid empty output. LeGend-3D's joint success is slightly below its Refuted verdict accuracy because some otherwise correct answers fail the empty-output contract. This distinction complements the main paper's judgment--evidence analysis.

\paragraph{LocateAnything output route.}
The main-table Supported spatial score uses the 128-slice localization route, with claims mapped to the native localization template. These inputs and target sets match their G3 finding-only counterparts. A separate joint-output montage diagnostic yields no parseable verdicts or valid 3D boxes. The localization route supplies the spatial score; the montage diagnostic characterizes joint-output adherence.

\subsection{Patient-Cluster Confidence Intervals}
\label{sec:main-patient-ci}
We compute patient-cluster confidence intervals from the fixed main-result predictions. All 6,340 query IDs, tasks, and target boxes are aligned with the released manifests and linked to recorded global patient IDs across sources and organs. Each of 4,000 bootstrap replicates samples patients with replacement and retains all their queries and targets. Metrics are recomputed from pooled numerators and denominators; G4 balanced accuracy averages the two class accuracies within each replicate. The 2.5th and 97.5th percentiles form pointwise 95\% intervals. Paired model differences use identical patient draws. Intervals quantify patient-sampling uncertainty for the evaluated predictions.

The joined test cohort contains 1,822 recorded global patient IDs. LeGend-3D has G1--G3 target mIoU 33.83\% [32.55, 35.14], Recall@.20 58.54\% [56.66, 60.41], and Recall@.50 35.54\% [33.68, 37.42]. Its G4 verdict BA is 97.87\% [96.19, 99.23], while Supported target mIoU is 43.22\% [40.08, 46.44].
\paragraph{Paired supervised-adaptation differences.}
LeGend-3D SFT minus Qwen3-VL-8B: 33.42 [32.16, 34.70] percentage points in target mIoU. M3D + SFT minus M3D-Llama-7B: 2.39 [2.01, 2.78] percentage points in target mIoU.

Paired comparisons hold patient draws fixed while retaining each model's documented input and output protocol.

\subsection{Composition-Controlled Comparisons}
\label{sec:composition-controls}
We use the 6,340 task-wise SFT predictions and verify prediction IDs against the test manifest and GT boxes for the 5,465 positive G1--G3 queries. These queries contribute 6,939 target occurrences; repeated appearances across queries are retained. Maximum-summed-IoU one-to-one matching assigns zero to unmatched targets. The count comparisons average target IoU within each query before averaging across queries, unlike target-pooled main-table metrics.

The small/larger comparison stratifies by source, task, subtype, organ, and exact target count, defining small targets by normalized GT box volume below 0.1\%. Count comparisons are restricted to G1 and stratify by source and organ; rows marked + size also stratify by mean GT box volume. The supported samples are 5,606/6,939 target occurrences for size, and 1,696/2,152, 1,047/2,152, and 517/740 queries for the three count comparisons, respectively.

For each comparison in the main paper, both groups must contain at least five distinct source--case records within a stratum. Both adjusted means use weights proportional to $\min(n_0,n_1)$, where counts are target occurrences for size and queries for count. Unsupported observations remain in the unadjusted summaries but do not enter adjusted estimates. Mean-size sensitivity strata use normalized box-volume bins below 0.01\%, 0.01--0.1\%, and at least 0.1\%. The two-versus-three--four comparison is restricted to the Multi subtype; Single/Multi subtype cannot be controlled independently of the single/multiple contrast.

We draw 1,000 bootstrap samples of source--case clusters, keeping the original strata and weights fixed. Replicates losing either group in any stratum are omitted; the four rows retain 965, 983, 994, and 961 replicates. Intervals are percentile intervals conditional on this support procedure. Intervals describe composition-adjusted associations within common support; size denotes normalized box volume.

\paragraph{Positive overlap and target-level recall diagnostics.}
We additionally evaluate whether the maximum-summed-IoU assignment gives each GT target any positive overlap. This retains the same size strata and 5,606 supported target occurrences as the overlap comparison. Zero assigned overlap includes both non-overlapping predictions and one-to-one assignment competition.
For the additional count diagnostic, the outcome is target-level Recall@.20, not query-mean IoU or complete-set success. We restrict to G1 and stratify by source, organ, and each target's normalized box-volume bin ($<0.01\%$, 0.01--0.1\%, or $\geq0.1\%$). Unlike the query-level count comparisons above, overlap weights here use target occurrences. Requiring five source--case records per group leaves 2,297/3,314 targets supported and excludes 1,017 from adjusted estimation. The size and target-recall diagnostics retain 965 and 972 of 1,000 source--case bootstrap replicates, respectively, with fixed strata and overlap weights.

Adjusted positive-overlap coverage is 63.01\% for small targets and 89.66\% for larger targets (gap 26.65 points, 95\% CI [23.64, 29.60]). Adjusted individual-target Recall@.20 is 64.57\% for single-target and 52.46\% for multi-target queries (gap 12.11 points, 95\% CI [7.39, 16.27]). These results distinguish two effects: small-target difficulty is not confined to stringent overlap thresholds, and the count-associated deficit is not confined to an all-target success metric.

\subsection{Same-Image Query-Conditioned Localization}
\label{sec:query-conditioned-diagnostic}
We pair different queries only when source, case, organ, and recorded media path agree, and the G2/G3 GT set is an exact strict subset of the G1 GT set. This yields 1,375 pairs across 739 source--case records: 1,359 G2 pairs and only 16 G3 pairs. Pairs are formed retrospectively from existing predictions using the recorded inputs.

\begin{table}[t]
\suppTableStyle
\centering
\caption{\textbf{Same-image query-pair diagnostics.} Rates use 1,375 pairs; pairs sharing a record are not independent. Strict recovery requires valid output, correct cardinality, and all assigned IoUs meeting the threshold.}
\label{tab:query-conditioned}
\begin{tabular}{@{}lrr@{}}
\toprule
Diagnostic & Pairs & Rate (\%) \\
\midrule
Subset strict recovery@.20 & 774 & 56.29 \\
Subset strict recovery@.50 & 494 & 35.93 \\
Valid, unchanged predicted set & 6 & 0.44 \\
Unrequested target hit@.20 & 154 & 11.20 \\
Copied G1 strict recovery@.20 & 5 & 0.36 \\
\bottomrule
\end{tabular}
\end{table}

Table~\ref{tab:query-conditioned} separates changing the output set from correctly selecting the requested subset. The unrequested-target diagnostic matches subset predictions to the full G1 inventory and checks for assigned hits on excluded targets. The copied-G1 row scores the original discovery prediction against the requested subset. Averaging rates within each source--case record and then across records gives 56.64\% subset recovery@.20 and 10.51\% unrequested-target hits. The mean change in IoU for the requested targets, comparing their G1 localization with their subset-query localization using the same record weighting, is $-0.0086$. Query-dependent set changes coexist with errors in requested-target selection. This analysis predominantly characterizes G2 target selection.

\section{Set-GRPO: Protocol and Additional Results}\label{sec:supp-set-grpo}
All post-training methods start from the LeGend-3D SFT checkpoint and run for 200 additional updates. The starting checkpoint serves as the SFT baseline. Greedy decoding, the 1,608-query evaluation population, and spatial scoring are shared; trainable adapters and objectives are summarized in Table~\ref{tab:supp-posttrain-config}.

\paragraph{Recovery and retention.}
At IoU 0.50, Set-GRPO recovers 45 small-target occurrences while losing 32 SFT successes, and recovers 40 targets in multi-target queries while losing 24. Strictly complete multi-target queries increase from 43/740 to 49/740 (10 recovered, four lost). Allowing additional boxes, all-target coverage increases from 54/740 to 63/740. The two groups overlap, and target counts are computed per query.

\begin{table}[!t]
\suppTableStyle
\caption{\textbf{Post-training configurations.} Trained methods use 200 additional updates from the SFT checkpoint. All GRPO runs freeze vision.}
\label{tab:supp-posttrain-config}
\centering
\begin{adjustbox}{max width=\linewidth}
\begin{tabular}{@{}lll@{}}
\toprule
Method & Trainable adapters & Objective \\
\midrule
SFT reference & None & -- \\
Continued SFT & Vision, aligner, LLM & GT-answer NLL \\
MedLoc-R1 & LLM & Scheduled reward + GRPO \\
UniVG-R1 & LLM & Difficulty weighting + GRPO \\
Set-GRPO & LLM & Set-overlap reward + GRPO \\
\bottomrule
\end{tabular}
\end{adjustbox}
\end{table}

\subsection{How the Set Reward Accounts for Coverage}
For nonempty ground-truth set $G$, the maximum-summed-IoU assignment contains at most $\min(|B|,|G|)$ pairs. Thus the main-paper reward is bounded by $\min(|B|,|G|)/\max(|B|,|G|)$ and reaches one only when the cardinalities agree and every matched box has unit IoU. An empty prediction receives zero reward. One-to-one matching prevents multiple predictions from receiving independent credit for the same target. When predictions outnumber targets, additional unmatched boxes increase the denominator. When predictions do not outnumber targets, an extra unmatched box can leave the reward unchanged; precision and strict completeness are therefore reported alongside overlap. The reward is invariant to the serialization order of either set.

\subsection{Training and Evaluation Populations}
The G1 training pool contains 6,737 queries with either multiple targets or at least one small target. It includes 2,151 multi-target queries and 6,639 queries containing a small target, with 2,053 in their intersection. Small denotes normalized GT box volume below 0.1\%. Each query is paired with its CT input and target boxes. The conversion uses the RL training pool and 64 development queries. The development queries appeared during SFT and are disjoint from the RL training pool under the recorded identity checks. Set-GRPO, MedLoc-R1, and UniVG-R1 share the same training and development artifacts; continued SFT uses its separately prepared training artifact.

The 1,608-query evaluation population is separate: the union of all 740 multi-target G1 queries and 1,583 G1 queries containing a small target. Their intersection contains 715 queries, so the union adds 868 small single-target queries. It contains 2,770 target occurrences, of which 2,402 are small. All main post-training methods are scored on these same query IDs and targets.

\subsection{Optimization and Comparison Strategies}
Set-GRPO samples four responses per query and uses a query batch size of eight. Language-model LoRA has rank 32 and scaling 64. We optimize with AdamW at learning rate $10^{-6}$, using a policy clipping ratio of 0.2 and a reference-policy KL coefficient of 0.001.

MedLoc-R1~\citep{yang2026medlocr1} thresholds the continuous set score $r$ as $\mathbb{1}[r\geq\eta]$, progressively raising $\eta$ from 0.30 toward 0.80 as training satisfies success-rate and stability criteria. UniVG-R1~\citep{bai2025univgr1} weights query $q$'s normalized GRPO advantages by $w_q=\exp(1-\bar r_q)$, where $\bar r_q$ is its mean set score over the sampled responses. Continued SFT minimizes GT-answer negative log likelihood with learning rates $10^{-6}$ for the LLM and $2\times10^{-7}$ for the vision and aligner adapters.

\section{Anatomical Transfer and External Adaptation}
\label{sec:supp-transfer}
\subsection{Designated-Target Bone Localization}
Bone lesions are excluded from LeGend grounding training. The separate evaluation contains 795 designated-target queries: 98 DeepLesion3D and 697 Radboudumc queries. MLLM responses must contain exactly one valid 3D box; missing, invalid, and multiple-box responses score zero. The detector returns its highest-confidence candidate without access to the ground-truth target box. We evaluate designated-lesion localization on ULS23 volumes of interest.
Figure~\ref{fig:supp-success-cases}(m--o) compares Base and LeGend-3D on three selected successful cases from both Bone sources. Each comparison uses the same evaluated axial slice, and predicted boxes are projected only when they intersect that slice.

\subsection{External Organ Grounding}
\paragraph{External organ-grounding scoring.}
LeGend-3D adapts its vision encoder with LoRA on the M3D-Seg AbdomenCT-1K training split~\citep{ma2020abdomenct}. The comparison uses M3D-LaMed with its vision encoder unlocked during fine-tuning (Figure~4 of \citet{bai2024m3d}).
The 200-scan M3D-Seg test split yields 799 liver, kidney, spleen, and pancreas queries after excluding one empty spleen mask. The main comparison scores the first parsed box using the M3D rule: intersection volume divided by enclosing-box volume plus a small constant. A separate configuration using standard intersection-over-union and merged predictions gives 77.01\% mean IoU and 98.62\% Acc@.20.

\end{document}